\pdfoutput=1
\documentclass[fleqn,11pt]{wlscirep}
\usepackage[utf8]{inputenc}
\usepackage[T1]{fontenc}
\usepackage{lineno}

\usepackage{booktabs}
\usepackage{multirow}
\usepackage{longtable}
\usepackage[charter,cal]{mathdesign}
\usepackage{graphicx}
\usepackage{caption}
\usepackage[export]{adjustbox}
\usepackage{makecell}

\usepackage{xspace}

\newcommand{\name}{{QuadCoMS}\xspace}

\DeclareCaptionLabelFormat{extd-only}{#2}

\title{
A four-branch contrastive learning framework for metabolite identification from tandem mass spectra
}

\author[1]{Manuel Ruiz-Botella}
\author[2]{Jordi Capellades}
\author[3,4]{Roger Gin\'e}
\author[2,3,4]{Oscar Yanes}
\author[1,5,*]{Marta Sales-Pardo}
\author[1,5,6,*]{Roger Guimer\`a}

\affil[1]{Department of Chemical Engineering, Universitat Rovira i Virgili, Tarragona 43007, Catalonia}

\affil[2]{Metabolomics Platform, Institut de Recerca Biomèdica Catalunya Sud, Hospital Universitari Sant Joan de Reus, Reus 43204, Catalonia}

\affil[3]{Department of Electronic Engineering, Universitat Rovira i Virgili, Tarragona 43007, Catalonia}

\affil[4]{CIBER de Diabetes y Enfermedades Metabólicas Asociadas (CIBERDEM), Instituto de Salud Carlos III, Madrid 28029, Spain}

\affil[5]{Center for Computational Science and Applied Mathematics (ComSCIAM), Universitat Rovira i Virgili, 43007 Tarragona, Catalonia}
\affil[6]{ICREA, Barcelona 08007, Catalonia}

\affil[*]{Corresponding authors: Marta Sales-Pardo (E-mail: marta.sales@urv.cat); Roger Guimer\`a (E-mail: roger.guimera@urv.cat)}

\begin{abstract}
Assigning chemical structures to metabolites measured by tandem mass spectrometry (MS/MS) is essential for drug discovery from natural samples, clinical biomarker identification, and the mapping of biochemical pathways. However, structure annotation remains difficult because a single molecular formula can correspond to hundreds of isomeric candidates, and fragmentation spectra provide only a partial view of the underlying molecule. Here we introduce \name, a four-branch contrastive learning framework that aligns molecular and spectral representations within a shared 512-dimensional embedding space. Thanks to the joint alignment of four complementary representations and an inference-time asymmetric fusion mechanism, \name outperforms prior retrieval methods on the standardized MassSpecGym formula-constrained benchmark, achieving Recall@1 of 25.9\%, Recall@5 of 53.8\%, and Recall@20 of 78.4\% on the held-out test split. Furthermore, encoding spectra via a data-driven peak vocabulary rather than precursor-dependent subformulae eliminates the need for prior chemical formula annotations. Systematic analysis of the 512-dimensional latent space demonstrates that the cross-modal modality gap is a structured geometric displacement that collapses under deterministic Procrustes alignment. To illustrate the potential of the model, we show that \name reliably recovers the correct isomer among up to 256 formula-matched candidates and outline how its continuous spectral embeddings provide a direct conditioning signal for \textit{de novo} generative molecular graph models beyond fixed-database retrieval.
\end{abstract}
\begin{document}

\flushbottom
\maketitle

\section*{Main}

Identifying the chemical structures of small molecules from experimental data is key to addressing several pressing challenges, including the discovery of bioactive compounds from natural extracts\cite{wang2016}, the identification of clinical biomarkers\cite{wishart2016}, the characterization of unknown metabolites in environmental and biological samples\cite{kind2018}, and understanding the biochemical networks that sustain cellular function\cite{duehrkop2019}. Tandem mass spectrometry (MS/MS) is a key  technique for this problem because it reveals not only the mass of an ionized molecule, but also the masses of structurally informative fragment ions produced by collisional fragmentation, including collision-induced dissociation (CID) and higher-energy collisional dissociation (HCD). In untargeted metabolomics, thousands of such spectra can be acquired from a single biological sample, offering a window into the small-molecule composition of complex systems. Consequently, computational methods that can reliably assign structures to MS/MS spectra have the potential to benefit drug discovery, precision medicine, and fundamental biochemistry.

However, spectrum-to-structure annotation is a high-dimensional and exceedingly difficult inverse problem. A measured precursor mass does not uniquely determine a molecular structure, because many distinct isomers can share the same molecular formula, and the number of plausible candidates grows rapidly with molecular size. For example, PubChem contains over 44K known structures with chemical formula C$_{12}$H$_{18}$N$_2$O$_2$\cite{kalia2025}. Single MS/MS spectra compound this ambiguity because they capture only the subset of fragment ions that are both formed during dissociation and detectable by the instrument. Even for experienced analytical chemists, assigning a definitive structure from a query spectrum therefore remains unreliable without additional constraints. In practice, annotation rates are low: a recent large-scale search of experimental spectra against the GNPS reference library yielded positive identifications for only 2.3\% of queries\cite{martin2024}, and for a 293T cell sample 13\% of the labeled metabolites were known\cite{gao2025}. These areas stand to benefit greatly from machine learning tools that can rank candidate structures directly from spectral evidence while exploiting the rich but incomplete information contained in MS/MS fragmentation patterns.

Traditionally, computational annotation has relied on matching pipelines, where one compares query spectra against reference collections using spec-to-spec similarity\cite{kind2009}, sometimes augmented with learned embeddings such as Spec2Vec\cite{huber2021}, MSBERT\cite{zhang2024}, DreaMS\cite{bushuiev2025dreams}, or ChemEmbed\cite{faizankhan2025}. Predictive approaches instead learn mappings between molecules and spectra: mol-to-spec models simulate fragmentation from candidate structures\cite{ruttkies2016,wang2021,chen2024esp,perezribera2025,nowatzky2025,wang2026glacier}, spec-to-FP models predict molecular fingerprints from spectra\cite{duehrkop2015,goldman2023}, and spec-to-mol models attempt \textit{de novo} structure generation\cite{stravs2022,litsa2023,butler2023}. Although these methods have advanced the field, they remain limited by reconstruction error, incomplete library coverage, and sensitivity to instrument conditions that cause the same molecule to yield multiple distinct spectra. More recently, contrastive learning has shifted the paradigm by treating molecules and spectra as different views of the same entity. Rather than reconstructing an intermediate representation, models such as JESTR\cite{kalia2025}, CMSSP\cite{chen2024cmssp}, and ChemEmbed\cite{faizankhan2025} learn a joint embedding space in which matching molecule--spectrum pairs are placed close together and candidates are ranked by similarity in embedding space. Multi-view extensions such as MVP\cite{zhouchen2026} and fine-grained aligners such as FLARE\cite{chen2026flare} have further shown that complementary molecular and spectral views, and local peak--substructure relationships, carry information beyond single global embeddings, while parallel efforts align pretrained foundation models through lightweight projections\cite{krzakala2026}. Spectrum encoders nevertheless remain heterogeneous: JESTR\cite{kalia2025} encodes fixed-length \textit{m/z} histograms, whereas MVP\cite{zhouchen2026}, MIST\cite{goldman2023}, and FLARE\cite{chen2026flare} annotate peaks with precursor-dependent subformulae---information that is often unavailable in real untargeted workflows and must first be inferred. Benchmark studies such as MassSpecGym\cite{bushuiev2024msgym} and recent audits\cite{liu2026} have also emphasized that evaluation design can strongly affect reported performance, as data splitting strategies trade off leakage against domain shift. Therefore, further improvements in metabolite identification are necessary to ensure: (i) multi-view representations whose cross-modal alignment is preserved and exploited from training through inference; (ii) realistic, data-driven spectral encoders that do not require prior knowledge of the chemical formulas of fragments; and (iii) rigorous evaluation protocols that measure generalization to genuinely unseen chemical structures.

\begin{figure}[!tp]
  \centering
  \includegraphics[max width=\textwidth,max height=0.675\textheight,keepaspectratio]{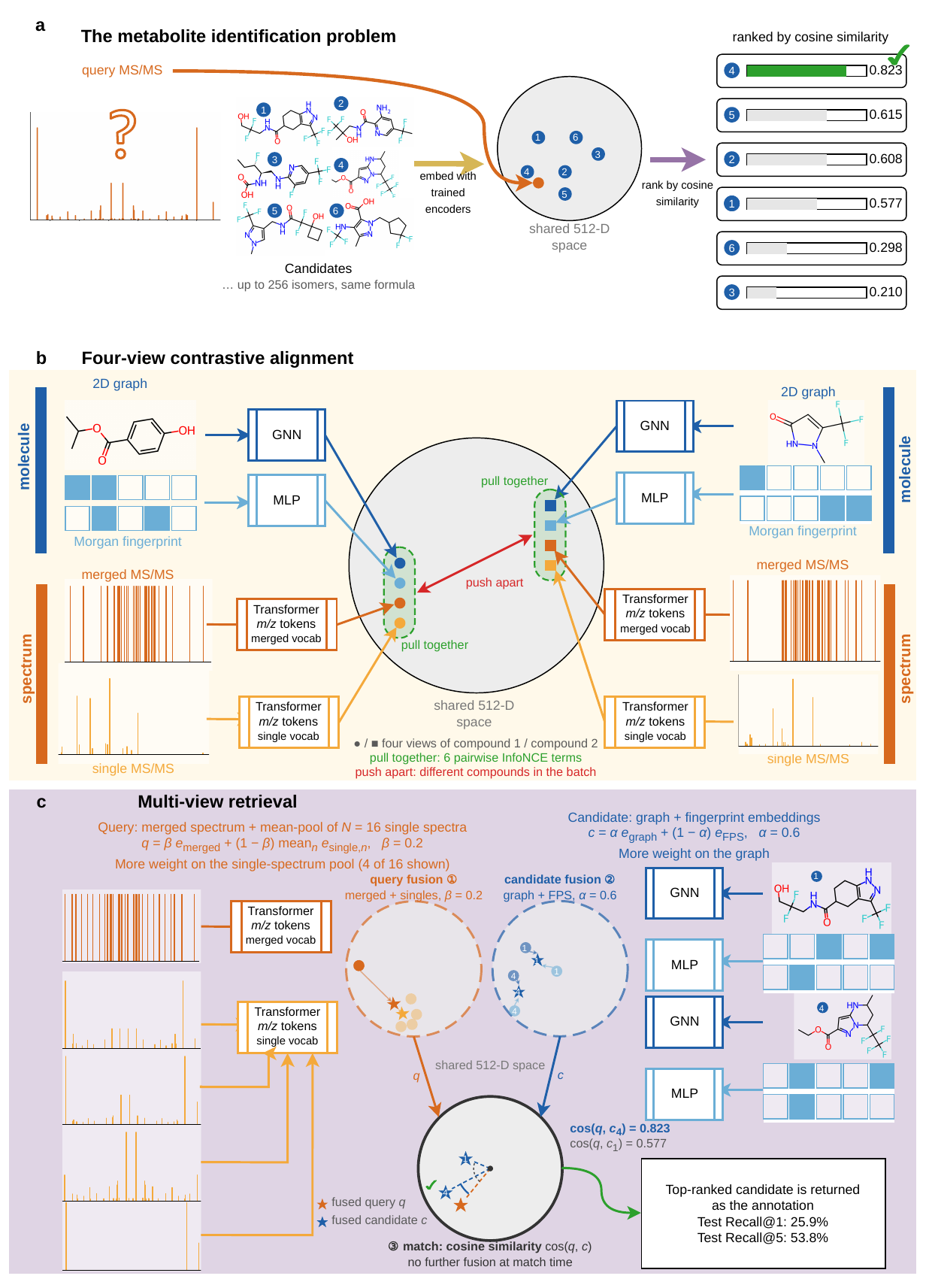}
  \caption{\small{\bf Four-branch contrastive framework for metabolite identification from tandem mass spectra.} {\bf a,} Formula-constrained retrieval. A query MS/MS spectrum (orange) is consistent with many candidate structures sharing the same molecular formula (blue). After four-view contrastive training, we embed the query MS/MS spectrum and the candidate molecules in a shared 512-dimensional space and rank candidates by cosine similarity to the query embedding; the correct structure is recovered at rank 1 (green). Example structures and spectrum are from the MassSpecGym validation set (six of the 13 formula-matched candidates for this query are shown). {\bf b,} Four-view contrastive alignment. We represent each compound by a molecular graph and a Morgan fingerprint (blue) and by merged and single MS/MS spectra (orange). A graph neural network (GNN), a multilayer perceptron (MLP), and two LLM-inspired spectrum tokenizers project these views into the shared space, where a symmetric six-term InfoNCE loss\cite{oord2018} pulls same-compound views together and pushes different compounds apart. Spectrum tokenization is detailed in Fig.~\ref{fig:vocab}. {\bf c,} Multi-view retrieval. We form the query embedding by fusing merged-spectrum and pooled single-spectrum embeddings (parameter $\beta$ controls the weight of the merged spectrum in the fused embedding; $\beta = 0$ is single-spectrum only and $\beta = 1$ is merged-spectrum only) and each candidate by combining graph and fingerprint embeddings (parameter $\alpha$ controls the weight of the graph; $\alpha = 0$ is fingerprint only and $\alpha = 1$ is graph only), then rank candidates by cosine similarity in the full 512-dimensional space. We select the fusion weights and pool size on the validation split (Fig.~\ref{fig:fusion}) and report test-set Recall@$K$ in Table~\ref{tab:benchmark}. The Recall@1 and Recall@5 shown in {\bf c} are MassSpecGym test-set values for Fused-16 ($N = 16$, $\beta = 0.20$, $\alpha = 0.60$).}
  \label{fig:overview}
\end{figure}
Here we introduce \name, a four-branch contrastive learning framework that aligns molecular representations (molecular graph and fingerprints) and spectral representations (individual spectra and consensus merged spectra) within a shared 512-dimensional embedding space (Fig.~\ref{fig:overview}). \name is built on two key mechanisms. First, we introduce a peak tokenization scheme that discretizes MS/MS spectra directly from their \textit{m/z} values using an informative vocabulary built exclusively on the training corpus, eliminating the reliance on precursor-dependent subformula annotations. Second, we formulate an asymmetric inference-time fusion mechanism in which all four trained views---combining molecular graphs with Morgan fingerprints for candidate structures, and merged spectra with single-measurement spectra for queries---are aggregated into unified representations before cosine-similarity ranking in the shared embedding space. We train \name on a curated corpus of 1.18 million single MS/MS spectra aggregated into 76,595 consensus spectra\cite{gine2026}---substantially larger than the MassSpecGym training set alone---while harmonizing validation and test splits with MassSpecGym and removing structurally similar training molecules (Maximum Common Edge Subgraph distance, MCES $<$ 10) to guarantee that reported performance reflects authentic generalization\cite{bushuiev2024msgym,liu2026}. 

On the standardized MassSpecGym test split, \name achieves a Recall@1 of 25.9\%, Recall@5 of 53.8\%, and Recall@20 of 78.4\%, outperforming all prior methods on the corrected formula-retrieval benchmark, including fine-grained subformula aligners such as FLARE (22.7\%)\cite{chen2026flare}, multi-view models such as MVP (14.0\%)\cite{zhouchen2026}, single-view contrastive models such as JESTR (11.8\%)\cite{kalia2025}, spec-to-fingerprint methods such as MIST (9.6\%)\cite{goldman2023}, and foundation-model alignment via MSAlign (6.7\%)\cite{krzakala2026}. Analysis of the 512-dimensional embedding space reveals that the cross-modal modality gap represents a systematic shift between the molecular and spectral embeddings of the same compound, and that a simple alignment can bring those two views together while keeping different compounds apart. Our results underscore the value of jointly aligning and fusing multiple molecular and spectral views, demonstrate the viability of formula-free \textit{m/z} tokenization, and highlight the potential of \name embeddings for downstream applications such as spectrum-conditioned \textit{de novo} molecular generation beyond fixed-database retrieval.

\section*{Methods}

\subsection*{A four-branch contrastive framework for formula-constrained retrieval}

Identifying a metabolite from a query MS/MS spectrum requires integrating heterogeneous evidence about the same underlying molecule. A candidate structure can be represented as a connectivity graph or as a substructure fingerprint; the experimental spectral measurements may appear as a consensus spectrum obtained by merging spectra acquired at different collision energies, on different instruments, and with CID or HCD\cite{faizankhan2025} or as individual spectra that retain instrument- and condition-specific detail. Metabolite identification is therefore inherently a multi-view problem: complementary molecular and spectral representations each capture partial, non-redundant information about chemical identity, and no single view is sufficient on its own. Methods that align only one molecular representation with one spectral representation---such as JESTR\cite{kalia2025}, which learns a single molecule--spectrum pair---or that train on multiple views but rank candidates through a single pre-selected pairing at inference---as MVP\cite{zhouchen2026}---therefore leave much of this evidence unused. \name is built on the premise that reliable annotation requires jointly aligning all relevant views during training and combining them at retrieval time.

The most demanding test of whether such multi-view alignment succeeds is structural discrimination among formula-matched isomers. When many candidates share the same molecular formula, precursor mass provides no discriminating power, and correct annotation depends entirely on subtle differences in fragmentation patterns. Evaluating models on easier candidate sets, where structures differ in formula or mass, can overstate progress by rewarding coarse discrimination rather than isomer resolution. We therefore focus on formula-constrained retrieval: given a query MS/MS spectrum, the model must identify the correct structure among up to 256 isomeric candidates sharing the same formula (Fig.~\ref{fig:overview}a). This setting corresponds to the molecular-formula retrieval protocol of the MassSpecGym benchmark\cite{bushuiev2024msgym} and provides a stringent evaluation of whether a model has learned fragmentation patterns informative enough to distinguish among chemically plausible alternatives.

Each compound is represented through four complementary views processed by dedicated encoders and projected into a shared 512-dimensional space (Fig.~\ref{fig:overview}b). On the molecular side, an attributed graph captures atom-level connectivity and local chemical environments, while a Morgan fingerprint summarizes substructure patterns in a fixed-length representation well suited to set-wise similarity search. On the spectral side, a consensus merged spectrum provides a stable global fragmentation signature across replicates and conditions\cite{faizankhan2025}, whereas an individual single spectrum preserves measurement-specific peak intensities and neutral-loss patterns that consensus aggregation may attenuate. Together, these four views span structural, substructural, and spectral evidence at both aggregated and instance-specific resolution.

Rather than optimizing alignment for a single molecule--spectrum pair, we train \name with a symmetric InfoNCE objective\cite{oord2018} averaged over all six pairwise combinations of the four views: molecule--merged spectrum, molecule--single spectrum, molecule--fingerprint, merged spectrum--single spectrum, merged spectrum--fingerprint, and single spectrum--fingerprint. This multi-view contrastive formulation has three consequences for formula-constrained retrieval. First, every representation of the same compound---whether molecular or spectral, merged or single---is encouraged to occupy a consistent region of the embedding space, so that no branch can specialize on spurious correlations invisible to the others. Second, negatives arise from all cross-compound view combinations in a batch, sharpening discrimination among formula-matched isomers whose global embeddings would otherwise remain close. Third, because each branch is explicitly aligned with every other branch, the representations learned at training time remain mutually compatible at inference, which is a prerequisite for fusing them into unified query and candidate embeddings rather than selecting one pairing a priori.

One of the innovations of \name relative to prior multi-view aligners is how these trained views are combined at retrieval (Fig.~\ref{fig:overview}c). Where MVP\cite{zhouchen2026} typically ranks candidates through a single molecule--spectrum view---for example, graph with consensus spectrum---\name fuses query and candidate branches before ranking by cosine-similarity in the 512-dimensional space. Candidate molecules are represented by a weighted fusion of graph and fingerprint embeddings, controlled by a parameter $\alpha$; query spectra are represented by a weighted fusion of the merged spectrum and one or more single spectra, controlled by a parameter $\beta$. These parameters are selected on the validation split before benchmarking the full \name pipeline against prior methods on the held-out MassSpecGym test split.

The asymmetric fusion reflects the distinct roles of the molecular and spectral views: structural candidates benefit from combining connectivity and substructure information, whereas query spectra benefit from integrating a stable consensus signature with single measurements that capture replicate variability. Relative to fine-grained aligners such as FLARE\cite{chen2026flare}, which score compatibility through local peak--substructure correspondences, \name instead learns globally aligned multi-view embeddings and aggregates them through this structured fusion step. Importantly, fusion yields substantially more discriminative rankings than any single view alone, as we show in the benchmark analysis below.

\begin{figure}[htbp]
  \centering
  \includegraphics[max width=\textwidth,max height=0.76\textheight,keepaspectratio]{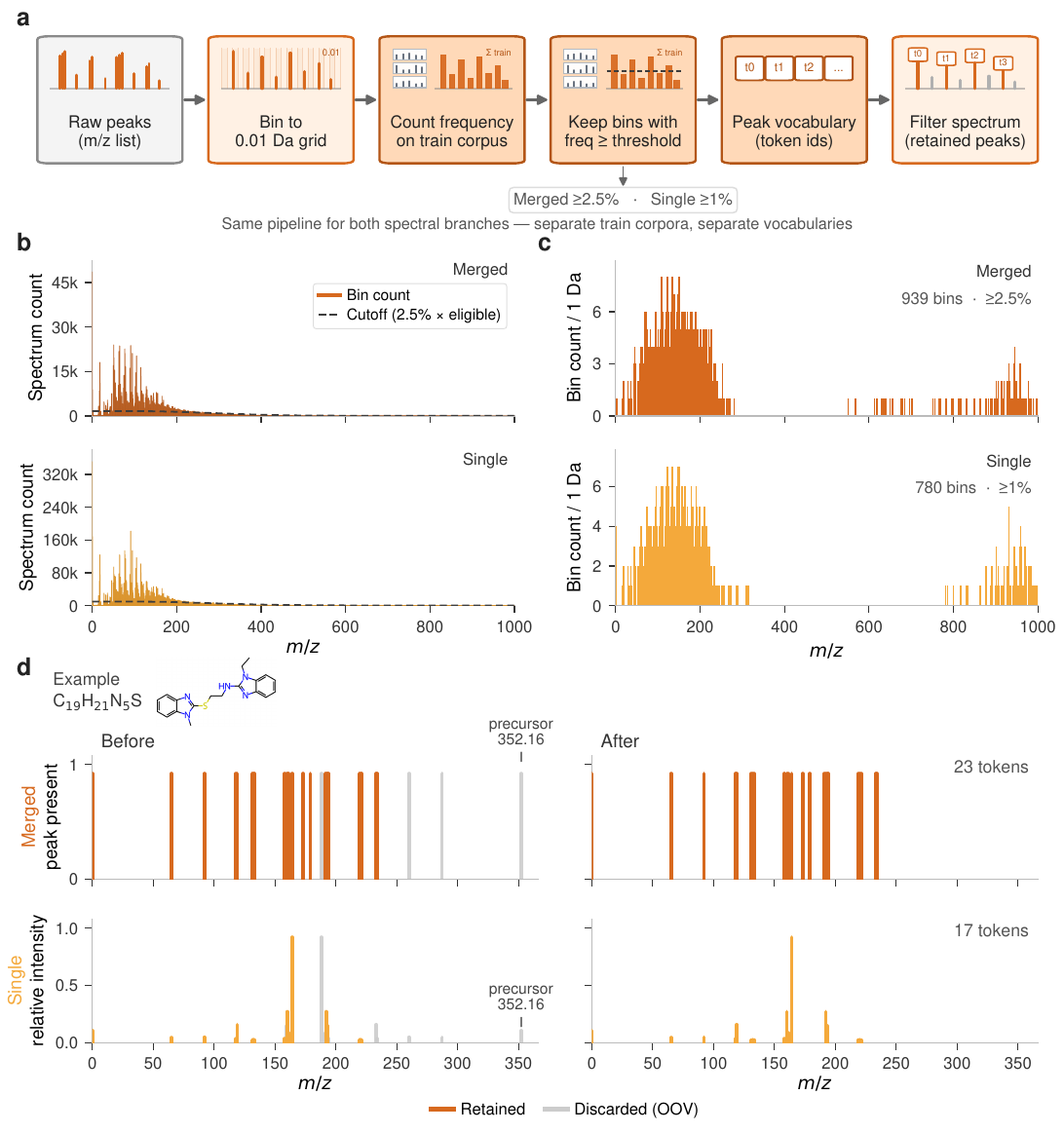}
  \caption{\small{\bf MS/MS peak vocabulary and tokenization.} {\bf a,} Preprocessing pipeline. We bin raw peaks at 0.01\,Da and compute the frequency of each bin on the train corpus as the number of spectra in which the bin appears over the number of spectra in which it could possibly appear. Bins above a branch-specific threshold frequency enter the vocabulary and become our tokens. We use the same pipeline for both spectral branches with different thresholds and resulting vocabularies (merged threshold frequency $\ge$2.5\%; single $\ge$1.0\%). {\bf b,} Vocabulary construction on the training corpora. The single histogram counts every training spectrum in which an \textit{m/z} bin appears; the merged histogram counts each molecule once. The dashed line is the moving count cutoff (frequency threshold $\times$ number of eligible spectra), which decreases at high $m/z$ as fewer molecules can have those peaks. {\bf c,} Distribution of the retained vocabulary. Retained 0.01\,Da bins (939 merged bins at $\ge$2.5\%; 780 single bins at $\ge$1.0\%) in each 1\,Da $m/z$ range. {\bf d,} Example molecule with merged (binary presence/absence of peak) and single (relative intensity of the peak) MS/MS spectra before and after vocabulary filtering. Retained peaks are in color; out-of-vocabulary peaks in grey. The peak at $m/z=352.16$ corresponds to the precursor ion and is discarded as out-of-vocabulary.}
  \label{fig:vocab}
\end{figure}

\subsection*{Data-driven peak tokenization eliminates reliance on precursor chemical formulas}

The spectral branches in \name rely on a complementary design choice that is central: encoding peaks as discrete \textit{m/z} tokens drawn from a data-driven vocabulary. We describe this LLM-inspired tokenization scheme in Fig.~\ref{fig:vocab}.

Many prior methods collapse each spectrum into a fixed-length intensity histogram: JESTR\cite{kalia2025}, for example, sums peak intensities into 1\,Da-wide \textit{m/z} bins to obtain a 1,000-dimensional vector. Others, including MVP\cite{zhouchen2026}, MIST\cite{goldman2023}, and FLARE\cite{chen2026flare}, annotate individual peaks with precursor-dependent subformulae---element counts assigned using the known molecular formula of the precursor---and encode each peak as a small formula-and-intensity vector before set or transformer aggregation. These subformula schemes can be chemically informative, but they require the precursor formula to label peaks, whereas \name tokenizes spectra from \textit{m/z} alone, drawing tokens from an LLM-inspired vocabulary built exclusively on the training corpus (Fig.~\ref{fig:vocab}a; construction algorithm and per-token features in Method Details).

Restricting the vocabulary to \textit{m/z} bins whose occupancy---the fraction of eligible training spectra carrying a peak at that mass---exceeds a certain frequency threshold (2.5\% for merged consensus spectra, 1.0\% for single spectra) yields compact vocabularies of 939 and 780 bins, respectively (Fig.~\ref{fig:vocab}b), together covering roughly a third of all peak occurrences in the training corpus (33.6\% for merged, 32.2\% for single) while discarding a long tail of rare, idiosyncratic peaks. The resulting tokens concentrate on recurrent low-mass fragments that drive molecular characterization---a mean selected \textit{m/z} of 217.3\,Da for the merged vocabulary and 224.7\,Da for the single vocabulary, against a 0--1000\,Da grid---while most rare or precursor-proximal peaks are discarded (Fig.~\ref{fig:vocab}c). This is complementary to findings that individual recurrent ions lack specificity in direct spectral matching\cite{uritboonthai2026}: whereas library matching relies on rare compound-specific peaks, deep representation learning requires peaks frequent enough to learn discriminative combinations across compounds. Figure~\ref{fig:vocab}d shows the practical consequence of vocabulary filtering on an example molecule: in-vocabulary peaks are retained as tokens, whereas out-of-vocabulary and outside-grid fragments are removed before encoding.

This tokenization strategy provides three key technical advantages: (i) it operates directly on raw query \textit{m/z} values without requiring pre-annotated chemical formulas; (ii) it concentrates model capacity on recurrent, diagnostic fragmentation patterns while filtering experimental noise; and (iii) combined with sinusoidal positional encodings of real-valued \textit{m/z}, it allows the transformer encoders to learn continuous mass relationships across discrete tokens. Together, this \textit{m/z}-only tokenization gives the spectral encoders the capacity needed to discriminate among formula-matched isomers without requiring precursor subformula annotation.

\section*{Results}

\subsection*{Inference-time fusion weights and pool size determine retrieval performance}

Combining the four trained branches at inference requires three decisions: (i) how many single spectra $N$ are pooled together before fusion with the merged spectrum (note that, whenever fewer than $N$ individual spectra are available for a given query molecule, we use all available spectra for that molecule); (ii) how the query embedding fuses the merged spectrum with the pooled single spectra (query fusion parameter $\beta$; $\beta = 0$ corresponds to single-spectrum query only, and $\beta = 1$ to merged-spectrum query only); and (iii) how the candidate embedding fuses graph and fingerprint representations (candidate fusion parameter $\alpha$; $\alpha = 0$ corresponds to fingerprint-only candidate embeddings, and $\alpha = 1$ to graph-only candidate embeddings). Before evaluating the full model, we select $N$, $\beta$, and $\alpha$ on the MassSpecGym validation split, using the formula-constrained retrieval protocol introduced above (Fig.~\ref{fig:overview}a) and measuring performance as Recall@$K$, that is, the fraction of queries for which the true molecule ranks within the top-$K$ candidates by cosine similarity in the 512-dimensional embedding space.

\begin{figure}[t!]
  \centering
  \includegraphics[max width=.85\textwidth,max height=0.62\textheight,keepaspectratio]{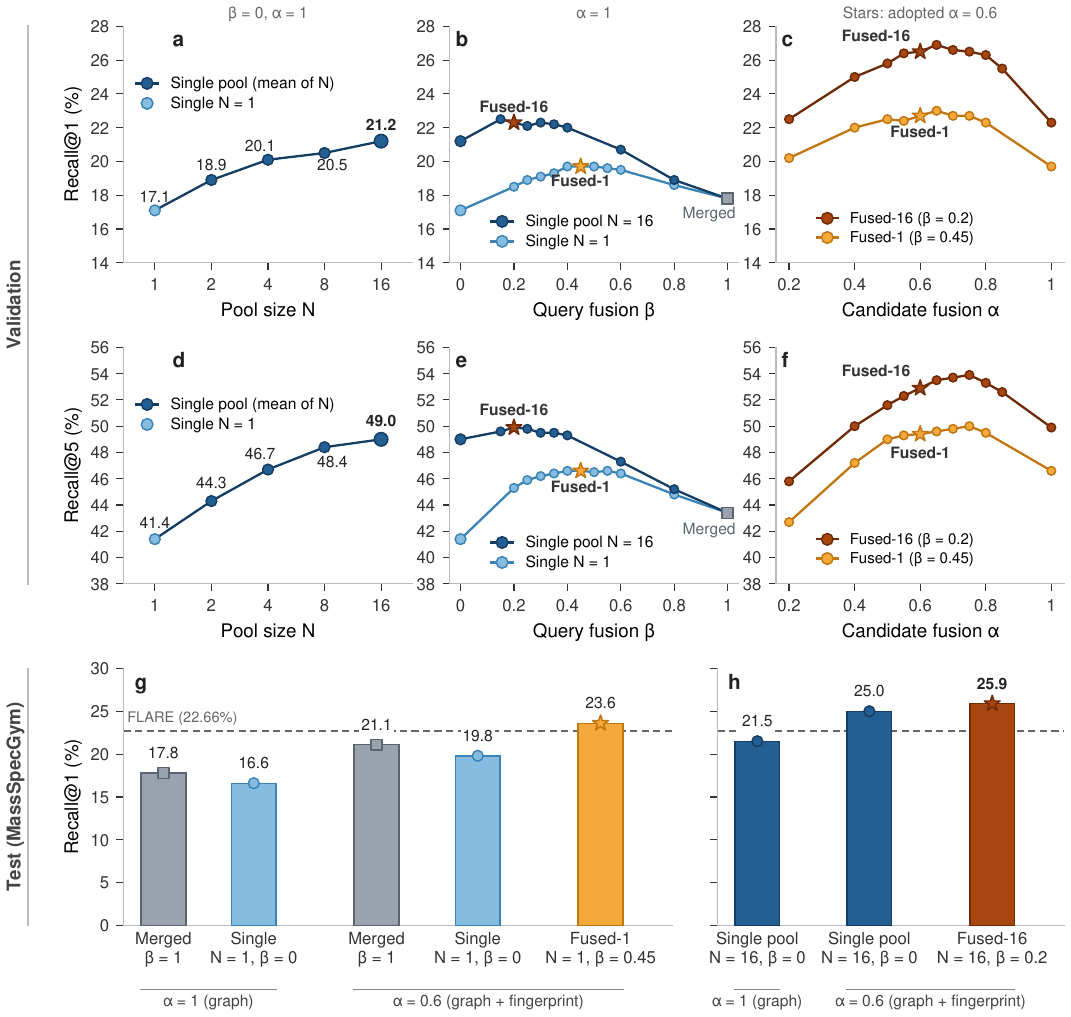}
  \caption{\small{\bf \name inference-time pooling and fusion ablations and test-set performance on MassSpecGym.}
  Each run keeps one colour and marker in every panel: grey squares, merged-only; light blue, Single $N = 1$; dark blue, Single pool $N = 16$; light-orange and dark-rust stars, Fused-1 and Fused-16. Panels {\bf a}--{\bf f}, validation split; {\bf g},{\bf h}, test split.
  {\bf a,}~Validation Recall@1 versus mean-pool size $N \in \{1, 2, 4, 8, 16\}$ with single spectra embeddings only ($\beta = 0$) and graph candidate embeddings only ($\alpha = 1$). Performance rises monotonically to 21.2\% at $N = 16$.\ $N = 1$ is the fixed single spectrum used for Fused-1, so it equals the $\beta = 0$ end of the Single $N = 1$ curve in {\bf b}; $N > 1$ averages randomly drawn single spectra. Panels in each row share the same $y$-axis.
  {\bf b,}~Validation Recall@1 versus query fusion parameter $\beta$ ($\alpha = 1$) for fixed-single queries (Fused-1 setting; star at $\beta = 0.45$, 19.7\%) and $N = 16$ mean-pool queries (Fused-16 setting; star at $\beta = 0.20$, 22.3\%, selected as the Recall@5 maximum in {\bf e}). As expected, both curves converge to merged-only performance when $\beta = 1$\ (grey square); their $\beta = 0$ ends are Single $N = 1$ and Single pool $N = 16$.
  {\bf c,}~Validation Recall@1 versus candidate fusion parameter $\alpha$ for Fused-1 ($\beta = 0.45$) and Fused-16 ($\beta = 0.20$); the $\alpha = 1$ ends equal the stars in {\bf b}. Recall@1 peaks at $\alpha = 0.65$ (23.0\% and 26.9\%); the stars mark the adopted $\alpha = 0.60$ (22.7\% and 26.5\%), used for all test-set evaluations (Method Details).
  {\bf d}--{\bf f,} Same as {\bf a}--{\bf c}, but for Recall@5 instead of Recall@1; stars mark the same selected operating points ($N = 16$; $\beta = 0.45 / 0.20$; $\alpha = 0.60$); Recall@5 peaks at $\alpha = 0.75$ for both paths.
  {\bf g,}~MassSpecGym test-set Recall@1 for $N = 1$ queries. Merged-only ($\beta = 1$) and single-only ($\beta = 0$) queries with graph-only candidates ($\alpha = 1$; 17.8\% and 16.6\%) and with graph + fingerprint candidates ($\alpha = 0.60$; 21.1\% and 19.8\%), and Fused-1 ($\beta = 0.45$, $\alpha = 0.60$; 23.6\%). Each bar is a separate run; brackets group the bars by $\alpha$.
  {\bf h,}~Same for $N = 16$ queries: Single pool $N = 16$ ($\beta = 0$) with $\alpha = 1$ (21.5\%) and $\alpha = 0.60$ (25.0\%), and Fused-16 ($\beta = 0.20$, $\alpha = 0.60$; 25.9\%).
  In {\bf g,h}, the dashed line indicates the highest Recall@1 in the literature (22.7\%), for FLARE\cite{chen2026flare}.
  }
  \label{fig:fusion}
\end{figure}
We start with the single-spectrum side of the query. Aggregating replicate-level fragmentation detail across $N$ single spectra provides a consistent gain in isomer resolution, independently of fusion with the merged spectrum. Holding $\beta = 0$ (single-spectrum query only) and $\alpha = 1$ (graph-only candidates) and varying only the number $N$ of single spectra averaged into the query embedding, validation Recall@1 rises monotonically from 17.1\% at $N = 1$\ (the same fixed single spectrum used for Fused-1) to 21.2\% at $N = 16$ across the sweep $N \in \{1, 2, 4, 8, 16\}$ (Fig.~\ref{fig:fusion}a), with the same monotonic gain at Recall@5 (41.4\% to 49.0\%; Fig.~\ref{fig:fusion}d). Accordingly, we choose $N = 16$ for all subsequent mean-pool evaluations (Fused-16), although we also keep the $N=1$ setting (Fused-1) to better quantify, at each stage, the effect of pooling individual spectra.
Thus, Fused-1 and Fused-16 share the same candidate-side fusion (graph + fingerprint, weighted by $\alpha$), but differ in whether the single-spectrum term is a fixed measurement or a $N$-pooled aggregate. We tune $\alpha$ and $\beta$ for each setting separately.
%
%
%

The query fusion parameter $\beta$ determines how much of the single-spectrum embedding---fixed for Fused-1, $N = 16$ pooled for Fused-16---should be tempered with the merged-spectrum embedding, and the optimal balance depends on which construction is used (Fig.~\ref{fig:fusion}b,e; $\alpha = 1$). For the Fused-1 path, validation Recall@1 climbs from 17.1\% at $\beta = 0$ to a maximum of 19.7\% at $\beta = 0.45$. For the Fused-16 path, the optimum occurs earlier: Recall@1 is highest at $\beta = 0.15$ (22.5\%), and we adopt $\beta = 0.20$ (22.3\% Recall@1), the Recall@5 maximum (49.9\%) and within 0.2 points of the Recall@1 maximum. Both curves converge to the same merged-only validation performance (17.8\%) as $\beta \rightarrow 1$, where queries reduce to merged-only embeddings for both Fused-1 and Fused-16; the same convergence and ordering of optima hold at Recall@5 (Fig.~\ref{fig:fusion}e). This separation between optima indicates that $N=1$ and $N=16$ queries tolerate different merged--single balances: once singles are aggregated across 16 catalog spectra, less merged weight is needed than when the query relies on a single fixed measurement. We fix $\beta = 0.45$ for Fused-1 and $\beta = 0.20$ for Fused-16.

Finally, the candidate fusion parameter $\alpha$ plays a role analogous to $\beta$'s but on the molecular side, weighting graph against fingerprint embeddings when scoring candidate structures (Fig.~\ref{fig:fusion}c,f). For Fused-1 ($\beta = 0.45$), validation Recall@1 rises from 20.2\% at $\alpha = 0.20$ to a maximum of 23.0\% at $\alpha = 0.65$, remaining near plateau between $\alpha = 0.60$ and 0.7. The Fused-16 setting ($\beta = 0.20$) follows the same shape at consistently higher recall, peaking at 26.9\% at $\alpha = 0.65$; the same ordering holds at Recall@5 (Fig.~\ref{fig:fusion}f). We adopt $\alpha = 0.60$ for both paths---within one grid point of the validation optimum at Recall@1 in each case---trading a small residual gain for a setting less likely to overfit the validation split. The stars in Fig.~\ref{fig:fusion}c,f therefore mark the adopted value (22.7\% and 26.5\% Recall@1), not the maximum; Recall@5 peaks later, at $\alpha = 0.75$, for both paths.

These ablations carry three implications for multi-view metabolite retrieval. First, query-side and candidate-side fusion are not interchangeable and require separate tuning---$\beta$ primarily governs spectral complementarity, whereas $\alpha$ governs molecular complementarity. Second, Fused-1 and Fused-16 reach different optimal $\beta$ precisely because they build the single-spectrum term differently (no pooling versus $N = 16$ pooling, respectively), showing that pooling changes how much consensus evidence a query still needs. Third, these trends hold at both Recall@1 and Recall@5 (Fig.~\ref{fig:fusion}a--f), indicating that the selected settings---$\beta = 0.45$ for Fused-1 and $\beta = 0.20$ for Fused-16; $\alpha = 0.60$ for both---are not an artifact of a single ranking threshold. We next apply both fusion paths, together with single-branch baselines, to the held-out MassSpecGym test split.

\subsection*{\name outperforms state-of-the-art methods on standardized formula-constrained retrieval}

\begin{table}[t!]
    \centering
    \begin{adjustbox}{max width=\textwidth}
    \begin{tabular}{lllcrrr}
    \hline
    \textit{Method} & \textit{Paradigm} & \textit{Spectrum encoding} & \textit{Query unit} & \textit{R@1} & \textit{R@5} & \textit{R@20} \\
    \hline
    MSAlign\cite{krzakala2026} & Foundation-model alignment & DreaMS + ChemBERTa & Per spectrum & 6.7 & 19.8 & 40.6 \\
    MIST\cite{goldman2023} & Spec-to-FP retrieval & Subformula peak tokens & Per spectrum & 9.6 & 22.1 & 41.1 \\
    JESTR\cite{kalia2025} & Single-view global contrastive & 1\,Da \textit{m/z} histogram & Per spectrum & 11.8 & 33.5 & 61.5 \\
    MVP\cite{zhouchen2026} & Multi-view contrastive (single pairing) & Subformula peak tokens & Per molecule & 14.0 & 36.9 & 68.1 \\
    FLARE\cite{chen2026flare} & Fine-grained peak--node contrastive & Subformula peak tokens & Per spectrum & 22.7 & 50.0 & 75.2 \\
    \name Fused-1 & Four-view fusion contrastive & \textit{m/z} vocabulary tokens & Per molecule & 23.6 & 49.8 & 75.6 \\
    \textbf{\name Fused-16} & Four-view fusion contrastive & \textit{m/z} vocabulary tokens & Per molecule & \textbf{25.9} & \textbf{53.8} & \textbf{78.4} \\
    \hline
    \end{tabular}
    \end{adjustbox}
    \caption{\small{\bf MassSpecGym formula-constrained retrieval on the test split.} We report Recall@$K$ for ranking the correct structure among up to 256 isomeric candidates by cosine similarity in a shared 512-dimensional embedding space. Baseline numbers are taken from the corrected formula-known leaderboard in MassSpecGym in the Wild\cite{liu2026} (Table 3); MSAlign corresponds to the corrected DreaMS + ChemBERTa alignment entry. Fused-1 ($\alpha = 0.60$, $\beta = 0.45$) and Fused-16 ($\alpha = 0.60$, $\beta = 0.20$) are evaluated at epoch 150 with asymmetric inference-time fusion. We report paradigm, spectrum encoding, and query unit to distinguish retrieval design choices across methods. 
    Bold indicates the best performer at each metric.}
    \label{tab:benchmark}
\end{table}
To comprehensively evaluate \name, we apply the Fused-1 and Fused-16 settings to the held-out MassSpecGym test split \cite{bushuiev2024msgym}, following the formula-constrained retrieval protocol, and benchmark against state-of-the-art retrieval methods. Following MassSpecGym in the Wild \cite{liu2026}, we report results on the formula-known track under corrected candidate canonicalization, using the audited leaderboard from that study for every baseline in Table~\ref{tab:benchmark}.

We compare \name to five published methods spanning the main retrieval paradigms in metabolomics machine learning: foundation-model alignment (MSAlign\cite{krzakala2026}), spec-to-fingerprint retrieval (MIST\cite{goldman2023}), single-view global contrastive learning with fixed \textit{m/z} histograms (JESTR\cite{kalia2025}), multi-view contrastive learning with a single molecule--spectrum pairing at inference (MVP\cite{zhouchen2026}), and fine-grained peak--node contrastive alignment with subformula peak tokens (FLARE\cite{chen2026flare}). We exclude three additional entries in Table~3 of ref.~\cite{liu2026} that fall outside this strict $\mathrm{MCES} \ge 10$, target-free evaluation setting: MIST 4M-aug, which augments training with synthetic spectra for 4M molecules filtered only at $\mathrm{MCES} > 2$, and ICEBERG and GLACIER, which are forward \textit{mol-to-spec} simulators and whose full-split evaluation imputes missing test collision energies by maximizing similarity against the ground-truth structure. Table~\ref{tab:benchmark} reports Recall@1, @5, and @20 alongside each method's spectrum encoding and query unit, so that differences in retrieval design are visible next to the numbers they produce. \name--Fused-16 sets a new state of the art on this track, reaching 25.9\%, 53.8\%, and 78.4\% Recall@1/@5/@20 and surpassing FLARE\cite{chen2026flare}, the strongest prior method---while encoding query spectra from \textit{m/z} alone, without precursor subformula annotation at encoding time. Fused-1, the same fusion with one fixed single spectrum ($\alpha = 0.60$, $\beta = 0.45$), reaches 23.6\%, 49.8\%, and 75.6\%.

\name's advantage over FLARE is not carried by any single branch; it emerges from how the trained views are combined at inference, using the Fused-1 and Fused-16 paths defined above (Fig.~\ref{fig:fusion}g,h; Method Details; Recall@5 and Recall@20 for every run in \ref{tab:testruns}). Querying with only the consensus merged spectrum, or with only a fixed single spectrum, and scoring candidates by graph similarity alone ($\alpha = 1.0$), yields 17.8\% and 16.6\% Recall@1 on the test split, respectively---both below FLARE, and evidence that neither replicate aggregation nor single-measurement detail alone is sufficient to resolve formula-matched isomers. Candidate fusion alone already helps: with graph + fingerprint scoring ($\alpha = 0.60$), the same merged-only and single-only queries reach 21.1\% and 19.8\%. Combining both molecular representations (graph + fingerprint, $\alpha = 0.60$) with both spectral representations through the Fused-1 path ($\beta = 0.45$) raises test-set Recall@1 to 23.6\% (+5.8 and +7.0 percentage points over the merged-only and single-only baselines, respectively, of which +2.5 and +3.8 points come from query fusion, measured against the same queries at $\alpha = 0.60$), already exceeding FLARE\cite{chen2026flare} (22.7\%) without subformula annotation (Fig.~\ref{fig:fusion}g). Replacing the fixed single spectrum with the $N = 16$ mean-pool established in the Fused-16 path closes the remaining gap: pooling alone, without merged-spectrum blending or fingerprint candidate fusion ($\beta = 0$, $\alpha = 1$), reaches 21.5\% Recall@1 on the test split, showing that per-molecule spectrum aggregation helps in its own right, and 25.0\% with graph + fingerprint candidates ($\alpha = 0.60$), already above Fused-1; combining the Fused-16 path's pooled-single query with the same graph--fingerprint candidate fusion as Fused-1 ($\beta = 0.20$, $\alpha = 0.60$) reaches 25.9\% Recall@1 (+2.3 percentage points over Fused-1\ and +0.9 over Single pool $N = 16$ at $\alpha = 0.60$), the best result among all configurations tested (Fig.~\ref{fig:fusion}h). Three views (pooled single spectra, graph and fingerprint) are therefore enough to exceed FLARE; the merged spectrum adds the final 0.9 points.

These results carry three implications for multi-view metabolite retrieval. First, \textit{m/z}-only tokenization is competitive with, and in several cases exceeds, approaches that rely on chemically richer but formula-dependent encoders: even the Single $N=1$ approach (16.6\% Recall@1), which uses one spectral branch, graph-only candidate scoring, and no inference-time fusion, surpasses MSAlign\cite{krzakala2026} (6.7\%), MIST\cite{goldman2023} (9.6\%), JESTR\cite{kalia2025} (11.8\%), and MVP\cite{zhouchen2026} (14.0\%)---spanning foundation-model alignment, spec-to-FP retrieval, 1\,Da histograms, and subformula-based multi-view contrastive learning with a single pairing. FLARE\cite{chen2026flare} (22.7\%) is the only prior method that remains above this single-branch configuration, and both Fused-1 (23.6\%) and Fused-16 (25.9\%) exceed it without subformula annotation at query encoding time. Second, jointly fusing query spectra (merged + single) and candidate molecules (graph + fingerprint) explains most of the gain over any individual view, and also surpasses MVP\cite{zhouchen2026} (14.0\%), the only other method that trains on four views but ranks candidates through a single pre-selected pairing at inference. Finally, the remaining gain from Fused-1 to Fused-16 stems specifically from replacing a fixed single spectrum with the $N$-pooled query defined by the Fused-16 path (Fig.~\ref{fig:fusion}g,h), not from adding candidate fusion, which is already active in Fused-1: Single pool $N=16$ alone (21.5\% Recall@1, $\alpha = 1.0$) does not match the full query--candidate combination realized in Fused-16; with the same candidate fusion ($\alpha = 0.60$) it reaches 25.0\%, so blending in the merged spectrum adds the last 0.9 points. The merged spectrum thus matters most when the query holds one acquisition: adding it to the single-spectrum query raises Recall@1 by 3.8 points at $N = 1$ (19.8\% to 23.6\%) but by 0.9 points at $N = 16$ (25.0\% to 25.9\%), as the earlier validation $\beta$ optimum for Fused-16 already suggested (Fig.~\ref{fig:fusion}b).

\subsection*{Aligning molecular and spectral embeddings in the shared latent space to bridge the modality gap}

A central promise of contrastive learning in metabolomics is that learning a joint latent space between molecules and spectra will enable direct spectrum-to-structure reconstruction---\textit{de novo} generating candidate molecular graphs from tandem mass spectra without searching a fixed reference database. Indeed, most molecular contrastive frameworks highlight spectrum-conditioned generation as an immediate next step\cite{kalia2025,chen2024cmssp,faizankhan2025,zhouchen2026}. Yet, in practice, no existing method has accomplished direct \textit{de novo} structure reconstruction from contrastive MS/MS embeddings. As benchmark surveys have underscored\cite{liu2026}, current generative and \textit{de novo} annotation pipelines---such as MSNovelist\cite{stravs2022}, Spec2Mol\cite{litsa2023}, DiffMS\cite{bohde2025diffms}, and FRIGID\cite{bohde2026frigid}---continue to rely on predicting intermediate discrete targets (such as molecular fingerprints via encoders like MIST\cite{goldman2023}, or fragmented subformulae) rather than conditioning continuous generative priors directly on learned spectral embeddings.

Evidence from other multimodal domains indicates that direct cross-modal generation from contrastive latents is achievable when coupled with appropriate generative decoders, as demonstrated by text-to-image diffusion models (such as unCLIP / DALL-E 2\cite{ramesh2022} and latent diffusion\cite{rombach2022}) as well as multimodal retrieval-augmented generation (RAG) pipelines\cite{lewis2020}. Crucially, however, investigations in vision-language contrastive learning have revealed an intrinsic geometric obstacle: the so-called \textit{modality gap}\cite{liang2022}. Optimizing a contrastive InfoNCE loss over cosine similarity aligns the relative angles of paired instances across modalities, but it does not force their representations to occupy overlapping regions in embedding space. Instead, different data modalities segregate into disjoint clusters, driven by architectural inductive biases, initialization disparities, and the geometry of high-dimensional spheres\cite{liang2022}. For cross-modal retrieval from a candidate database, this global displacement is largely innocuous because all candidate structures in a query pool experience approximately the same relative offset. For generative reconstruction, however, where a molecular decoder trained to produce graphs from molecular latent vectors is conditioned at inference on an incoming spectral embedding, an unaddressed modality gap represents a severe distributional shift that can derail generation into out-of-distribution hallucinations.

\begin{figure}[htbp]
  \centering
  \includegraphics[max width=\textwidth,max height=0.72\textheight,keepaspectratio]{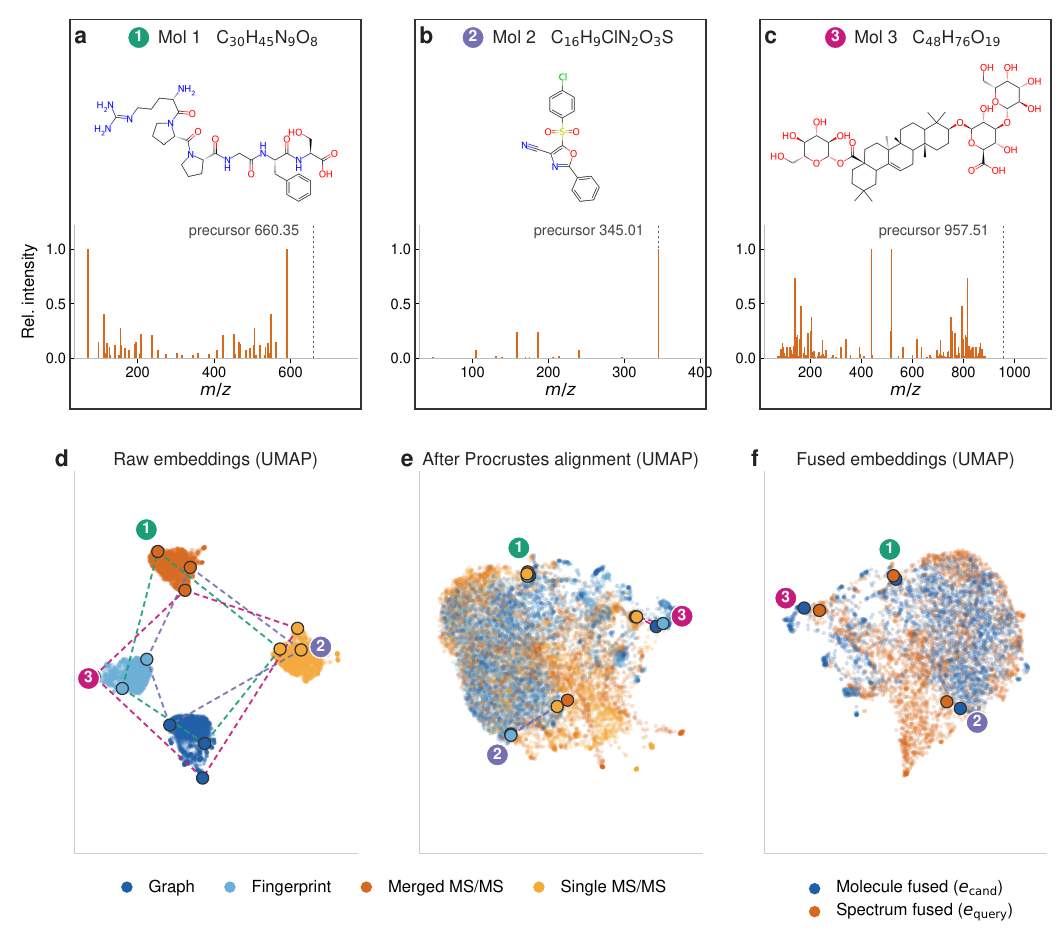}
  \caption{\small{\bf Modality gap characterization and four-view alignment in the 512-dimensional embedding space.} {\bf a}--{\bf c,} Structures (drawn at the same scale) and measured single MS/MS spectra of three exemplar compounds, each pair framed as one panel: {\bf a,} Mol 1, a peptide; {\bf b,} Mol 2, a heteroaromatic sulfonamide; {\bf c,} Mol 3, a glycosylated steroid. The dashed vertical line marks the precursor $m/z$. Numbered badges identify the same compounds in {\bf d}--{\bf f}. {\bf d,} Unsupervised UMAP projection of raw validation embeddings across the four views: molecular graph (dark blue), Morgan fingerprint (light blue), consensus merged MS/MS (dark orange), and single MS/MS (light orange). Dashed lines, coloured by compound, connect the four views of each exemplar, revealing a systematic modality gap between molecular and spectral representations. {\bf e,} Post-alignment geometry following per-view mean-centring and paired Procrustes orthogonal rotation into the graph reference frame in 512 dimensions. The four views of each compound collapse into close proximity. {\bf f,} Fused molecular ($e_{\mathrm{cand}}$, blue) and spectral ($e_{\mathrm{query}}$, orange) embeddings in the aligned space, showing high cross-modal overlap for paired exemplar compounds (dashed lines). 2D projections are for visualization; retrieval metrics are computed in the full 512-dimensional space.}
  \label{fig:embedspace}
\end{figure}
Following this modality-gap literature, we systematically analyze the geometry of \name's 512-dimensional embedding space on the MassSpecGym validation split to determine whether a modality gap separates molecular and spectral representations and whether this gap can be bridged (Fig.~\ref{fig:embedspace}).

Unsupervised UMAP visualization of the raw 512-dimensional validation embeddings reveals a pronounced modality gap across the four views (Fig.~\ref{fig:embedspace}d). Molecular representations (graph in dark blue, fingerprint in light blue) and spectral representations (consensus merged in dark orange, single spectra in light orange) separate into distinct, non-overlapping clusters across the manifold. Connecting the four representations of three diverse exemplar metabolites 
traces wide quadrilaterals that span the full projection, confirming that cosine-similarity contrastive training leaves a substantial cross-modal offset.

We next test whether this modality gap represents irreconcilable structural distortion or a structured, affine transformation. Following alignment techniques from vision-language representations\cite{liang2022}, we apply per-view mean-centering and a paired Procrustes rotation (fitting an orthogonal transformation of the fingerprint, merged, and single views into the graph reference frame in 512 dimensions). This transformation collapses the four views of each exemplar compound into tight, compact groupings (Fig.~\ref{fig:embedspace}e). The paired structures and experimental spectra of the three exemplars (Fig.~\ref{fig:embedspace}a--c) illustrate that this metric collapse preserves authentic chemical specificity rather than washing it out: distinct compounds remain separated across the space while their respective molecular and spectral views coincide. This indicates that \name's four branches learn mutually compatible representations related by an approximate affine transformation, and that the apparent modality gap can be bridged by deterministic alignment without sacrificing structural resolution.
Moreover, inference-time query- and candidate-fused representations 
also exhibit extensive cross-modal overlap (Fig.~\ref{fig:embedspace}f). Paired molecular and spectral embeddings of the exemplar compounds now lie in direct proximity in the joint space.

Together, these results show that the modality gap in \name is a systematic offset that can be corrected with a simple linear alignment instead of an unsolvable barrier between branches. Showing that spectral embeddings can be mapped directly into the molecular embeddings provides a basis for conditioning generative graph models such as constrained graph diffusion architectures\cite{ruiz2026cocograph}. This allows for future full \textit{de novo} structure generation directly from learned spectral embeddings without intermediate discrete fingerprints.

\section*{Discussion}

Here we have introduced \name, a four-branch contrastive learning framework that integrates complementary molecular and spectral representations to address the challenge of metabolite identification from tandem mass spectra. Where previous multi-view models rank candidates through a single pre-selected molecule--spectrum pairing\cite{zhouchen2026} or rely on subformula-annotated peak tokens that require known precursor formulas\cite{goldman2023,chen2026flare}, \name jointly optimizes six pairwise cross-modal alignments during training and asymmetrically fuses all four views at inference while tokenizing spectra from \textit{m/z} alone.

Our ablation experiments demonstrate why this architecture succeeds. Rather than relying on a single structural or spectral description, fusing molecular graphs with substructure fingerprints on the candidate side and consensus merged spectra with replicate single measurements on the query side, yields substantial gains in isomer discrimination (+5.8 and +7.0 percentage points at Recall@1 over merged-only and single-only baselines in Fused-1; 25.9\% Recall@1 in Fused-16). Furthermore, our data-driven \textit{m/z} peak vocabulary demonstrates that discrete tokenization directly on mass captures recurrent diagnostic fragments while filtering out idiosyncratic experimental noise, completely removing the requirement for pre-annotated chemical formulas during query encoding.

Beyond benchmark retrieval, our analysis addresses the geometry of contrastive representations. In metabolomics, contrastive learning aligns the angles between paired molecule and spectrum embeddings, yet it leaves a modality gap\cite{liang2022} that has blocked direct generation of a structure from a spectrum embedding. We have shown that, in mass spectrometry, this gap is a systematic shift: a simple alignment brings the two views of the same compound together without degrading isomer discrimination. Learned spectral embeddings can therefore serve as continuous conditioning signals for generative architectures, without first predicting discrete fingerprints or fragmented subformulae.

Three constraints frame these results; they are shared by spectrum-based identification in general rather than specific to \name. First, as with any library or database search, retrieval can only return a structure that is present among the candidates, so a metabolite absent from reference libraries cannot be recovered by \name or by any other retrieval method. This is precisely the gap that \textit{de novo} generation conditioned on aligned spectral embeddings is meant to close. Second, the availability of replicate spectra depends on the experiment, not on the model. Pooling replicates ($N=16$) gives \name's highest accuracy when they exist, but it is not required: with a single acquisition, Fused-1 still reaches 23.6\% Recall@1 and exceeds every published baseline, including FLARE, and this is where the merged consensus spectrum contributes most (+3.8 points at Recall@1 over the single-only query, against +0.9 once 16 spectra are pooled). These results are a reason for mass spectrometry experiments to collect more than one acquisition per precursor whenever the method allows it, for example by a collision-energy ramp or by stepped collision energy. Third, our corpus contains $[\mathrm{M}+\mathrm{H}]^{+}$ spectra acquired in positive ionization mode, which is the predominant adduct in public spectral libraries and the standard setting of the MassSpecGym benchmark; the four-view training itself does not depend on the adduct and can be applied to negative mode and other adducts as matching training spectra become available. Likewise, most stereoisomers cannot be distinguished from MS/MS alone; this is a property of tandem mass spectrometry that affects every spectrum-based method, and it is resolved by orthogonal measurements such as chromatographic retention time or ion mobility.

Our results point directly to coupling \name's continuous latent space with valence-constrained molecular generative models, such as CoCoGraph\cite{ruiz2026cocograph}. Conditioning graph diffusion directly on gap-aligned spectral embeddings offers a principled route to \textit{de novo} structure generation for the vast unannotated ``dark metabolome''\cite{martin2024}, bypassing the limitations of fixed reference databases. Incorporating orthogonal analytical dimensions---including chromatographic retention times and ion mobility collision cross sections---into the multi-view framework will further sharpen isomer resolution. In summary, \name demonstrates that multi-view contrastive alignment and structured inference-time fusion provide a robust, efficient, and formula-free foundation for small-molecule identification, and downstream sets the basis for generative discovery.

\section*{Method Details}

\subsection*{Dataset curation}

We aggregated tandem mass spectra from 23 individual spectral libraries, dominated by four major repositories---NIST23, the reduced Agilent-METLIN library, GNPS2, and MS-DIAL 2025---following the curation described in Gin\'e et al.\cite{gine2026} (where NIST23 and Agilent-METLIN are licensed libraries, while GNPS2 and MS-DIAL are public repositories). This raw corpus comprised 2,270,668 MS/MS spectra across 119,157 unique molecules.

We deliberately reduced this heterogeneous collection through a sequence of stringent filters, rather than training on the raw corpus, because untuned pooling of low-resolution measurements and off-target adducts would inject noise that downstream cleaning cannot remove. Specifically, we retained only spectra from the four primary repositories, excluded those acquired on low-resolution instruments (such as single and triple quadrupoles or ion traps), isolated only $[\mathrm{M}+\mathrm{H}]^{+}$ adducts to avoid adduct-specific fragmentation artifacts, and discarded spectra with de facto nominal-mass fragment precision. Together, these filters yielded a high-quality working corpus of 1,177,832 single MS/MS spectra across 76,595 unique molecules, substantially larger than the MassSpecGym training split alone.

We then applied an identical four-step peak-cleaning protocol to every retained spectrum. First, we discarded fragments with \textit{m/z} greater than the precursor \textit{m/z} plus 0.5\,Da, an implausible range for a genuine fragment. Second, we normalized peak intensities relative to the maximum in each spectrum, discarded fragments below 2\% relative intensity, and renormalized the remainder to sum to one. We deliberately set this threshold rather than keeping all detected peaks because low-intensity peaks are dominated by chemical and electronic noise that is irreproducible across replicate measurements. Third, we sorted the surviving fragments and merged any falling within 0.01\,Da of one another, averaging their \textit{m/z} and summing their intensities, to collapse centroiding artifacts. Fourth, we computed the complementary neutral-loss peak (precursor \textit{m/z} minus fragment \textit{m/z}) for every remaining fragment, explicitly capturing the mass of the departing substructure. After this protocol, an average spectrum retained 22.21 fragment peaks before neutral losses were added.

We deliberately chose to construct a consensus merged spectrum for every molecule in addition to retaining its individual single spectra. Single measurements are affected by condition-specific variability that a consensus can average out, whereas single spectra retain replicate-specific detail. For the merged branch, we grouped all cleaned spectra sharing the same full InChIKey across all repositories indiscriminately, combining spectra of the same compound even when they originated from different spectral libraries. We took the union of their fragment and neutral-loss peaks, dropped intensity information to obtain a binary presence/absence signature, and re-applied the 0.01\,Da tolerance merge across replicates. This produced 76,595 unique consensus spectra---one per molecule---contracting the pooled peaks into 9,679,331 unique merged peaks (a mean of 126.37 peaks per molecule, spanning 32,528 unique formulas).

For the single-spectrum branch, we instead preserved every individual spectrum's aligned \textit{m/z}, intensity, and peak-type (fragment versus neutral loss) without merging across replicates. Spectra left with zero peaks after cleaning were removed, yielding a final single-spectrum training corpus of 1,170,990 spectra across the same 76,595 molecules (mean 15.29 spectra per molecule, pooling all retained spectra of each compound indiscriminately across the contributing databases, with neutral-loss peaks accounting for 50.0\% of the signal on average).

\subsection*{Harmonization with MassSpecGym and anti-leakage filtering}

We harmonized our train, validation, and test splits with the official MassSpecGym benchmark\cite{bushuiev2024msgym} at the level of the 14-character, 2D-structure InChIKey. This strict alignment prevents validation and test molecules from leaking into the training set and ensures evaluations use the correct candidate pools. For every molecule in our curated corpus, we assigned it to our validation or test split exclusively if it matched the corresponding official MassSpecGym fold by 2D InChIKey; all other molecules were assigned to our training split.

Because our corpus was independently curated from primary spectral repositories rather than downloaded pre-packaged from MassSpecGym, our validation and test splits represent the intersection of the official folds with our high-quality data: 2,983 of the 3,185 official validation molecules (93.7\% coverage) and 2,787 of the 2,998 official test molecules (93.0\% coverage). We deliberately evaluate only on this reachable subset to avoid mixing curation pipelines within a single split. Our initial training pool comprised 20,135 official MassSpecGym training molecules complemented by 44,032 additional molecules absent from the benchmark entirely (64,167 unique 2D-structure molecules in total).

Even with harmonized splits, near-duplicate structures can leak information: a training molecule that is chemically nearly identical to a validation or test molecule allows a model to memorize local structural motifs instead of learning generalizable fragmentation patterns. We deliberately chose Maximum Common Edge Subgraph (MCES) distance over exact InChIKey deduplication to guard against this, because MCES captures near-isomeric leakage on a continuous structural scale. Following the protocol advocated by MassSpecGym in the Wild\cite{liu2026}, we computed the MCES distance between every training molecule and the union of our validation and test sets. We banned any training molecule whose MCES distance to an evaluation molecule fell below 10. This rigorous structural filtering removed 2,698 unique 2D-structure training molecules, leaving a clean training set of 61,469 molecules (Extended Data Table~\ref{tab:mces}), ensuring the model is evaluated on genuinely unseen chemical spaces.

\subsection*{MS/MS peak vocabulary and tokenization}

We deliberately chose to tokenize MS/MS spectra directly from their \textit{m/z} values rather than annotating peaks with precursor-dependent subformulae. This ensures that the model can operate on raw query spectra without requiring a known precursor formula, unlike MVP\cite{zhouchen2026}, MIST\cite{goldman2023}, and FLARE\cite{chen2026flare}. We built this vocabulary using the same 0.01\,Da grid already introduced for peak cleaning (Dataset curation), applying it once more here as the discretization unit for tokenization. We constructed it exclusively on the leakage-filtered training corpus---never on validation or test spectra---to guarantee that no evaluation information could influence which peaks the model is able to represent. Separately for the merged and single branches, we applied the following four-step procedure:

\begin{enumerate}
\item We loaded the leakage-filtered training datasets. For the merged branch only, we additionally deduplicated the data by SMILES string, as a handful of distinct full InChIKeys map to identical SMILES (for example, tautomers or salts sharing a flattened structure). This procedure left 66,196 merged training molecules for vocabulary construction, compared with the full 66,918 molecules in Extended Data Table~\ref{tab:mces}. The single-branch vocabulary was constructed directly on all 1,009,967 leakage-filtered single spectra (corresponding to 66,918 molecules), without further deduplication.
\item For every 0.01\,Da bin, we computed the number of spectra (or, for the merged branch, molecules) carrying at least one peak in that bin. We also computed the maximum possible number of spectra that could physically host a peak in that bin---that is, the subset of spectra whose precursor exact mass is at least the bin's \textit{m/z}, because a fragment cannot exceed the mass of its precursor.
\item We defined the occupancy of each bin as the ratio between the number of observed peaks and the maximum possible number of peaks. We retained a bin if its occupancy met or exceeded a branch-specific threshold: 2.5\% for the merged branch and 1.0\% for the single branch. We deliberately set the single-branch threshold lower than the merged-branch threshold because single spectra are individually noisier and less exhaustively sampled than a molecule-level consensus; a stricter cutoff would have discarded a disproportionate share of genuinely informative peaks.
\item We mapped the retained bins to contiguous token indices $0, \dots, N-1$, sorted by \textit{m/z}. Every other bin, including the precursor-ion bin itself when it did not meet the threshold, was treated as out-of-vocabulary (OOV) and discarded before encoding (Fig.~\ref{fig:vocab}d).
\end{enumerate}

This procedure yielded a vocabulary of 939 bins for the merged branch (from 96,925 distinct bins observed in training, at $\ge$2.5\% occupancy) and 780 bins for the single branch (from 99,375 observed bins, at $\ge$1.0\% occupancy). These vocabularies retained 2,606,525 of 7,754,318 total peak occurrences in the merged training corpus (33.6\% coverage) and 13,713,242 of 42,585,911 peak occurrences in the single training corpus (32.2\% coverage), concentrated at low mass (mean selected \textit{m/z} of 217.3\,Da for the merged branch, spanning 0--998.5\,Da; 224.7\,Da for the single branch, spanning 0--998.5\,Da). The average single training spectrum visited 41.2 distinct 0.01\,Da bins before vocabulary filtering (a measure of raw spectral complexity), compared with 117.1 bins for the average merged consensus spectrum, whose union-of-replicates construction (Dataset curation) makes it substantially richer in distinct peaks than any one single measurement.

Each retained peak was mapped to its corresponding vocabulary index and embedded into the shared spectral hidden dimension ($d_{\mathrm{model}}=64$; Model architecture) through a learned lookup table. We deliberately added, rather than concatenated, a sinusoidal positional encoding computed directly from the peak's real-valued \textit{m/z}---instead of its position in the token sequence. This design choice ensures that the encoder can reason about absolute mass relationships between peaks rather than an arbitrary peak ordering:
\begin{equation}
\mathrm{PE}(mz)_{2i} = \sin\!\left(\frac{mz}{10000^{2i/d_{\mathrm{model}}}}\right), \qquad
\mathrm{PE}(mz)_{2i+1} = \cos\!\left(\frac{mz}{10000^{2i/d_{\mathrm{model}}}}\right).
\end{equation}
For the single-spectrum branch only, we summed two further per-peak features into this representation: the normalized peak intensity, passed through a small linear-plus-tanh projection, and the peak type (0 for fragment ion, 1 for neutral loss), embedded through a two-entry lookup table. We deliberately omitted both features from the merged branch because its construction collapses every replicate into a binary presence/absence signature (Dataset curation), leaving no single well-defined intensity or peak-type label to assign per peak. Finally, a learnable CLS token was prepended to every token sequence before it entered the Transformer encoder shared with the merged branch (Model architecture).

\subsection*{Model architecture}

We designed \name to process each compound through four dedicated encoder branches---graph, fingerprint, merged spectrum, and single spectrum (Extended Data Figs.~\ref{fig:arch-a}--\ref{fig:arch-d}). We architecturally specialized each branch to its own input view: atom-level connectivity for the graph, substructure content for the fingerprint, and consensus or replicate-specific fragmentation for the two spectral branches. Every branch reduces its input to a 512-dimensional feature vector. We then mapped these four vectors, through an identically structured but independently weighted projection head, into a shared 512-dimensional embedding space and L2-normalized them for cosine-similarity search (Extended Data Fig.~\ref{fig:arch-e}; Extended Data Table~\ref{tab:params}). We describe each branch's architecture in turn below.

\paragraph{Graph branch (Extended Data Fig.~\ref{fig:arch-a}).}
We represented each molecule as a 2D attributed graph with three complementary feature tensors. Every atom carries a 31-dimensional feature: a one-hot encoding of its element among the fifteen types present in our corpus (H, and fourteen heavier elements---B, C, N, O, F, P, S, Cl, Br, I, Ca, K, Na, and Mg), a normalized distribution over the sizes of the rings it belongs to (from three up to fourteen atoms, with larger rings pooled into one bin, and left at zero for atoms outside any ring), the fraction of its bonded neighbors that are heavy atoms versus hydrogens, and the fraction of its bonds that are bridges (bonds that lie outside any ring). Every bond carries an 18-dimensional feature: a one-hot bond order (single, double, or triple, after kekulizing aromatic rings), an analogous ring-size membership distribution, a bridge-bond indicator, and the distance between the two bonded atoms in a standard two-dimensional depiction of the molecule. Finally, a single 21-dimensional feature summarizes the whole molecule: its own ring-size distribution, whether its 2D depiction is planar, whether it forms one connected structure, the fraction of its bonds that are bridges, and the relative proportions of its bonds by multiplicity (single, double, triple, and any higher-order case).

We processed these three feature tensors using four stacked EnhancedGINE layers. We built these layers by extending standard edge-aware graph isomorphism network (GINE) layers to additionally inject the whole-molecule feature into every atom update. At each layer, every atom $i$ aggregates its own embedding with messages from its bonded neighbors $j$---each combined with the corresponding bond embedding $e_{ji}$---and with the whole-molecule embedding $g$, broadcast identically to every atom:
\begin{equation}
a_i = (1+\epsilon)\, x_i + \sum_{j \in \mathcal{N}(i)} \mathrm{ReLU}(x_j + e_{ji}) + g
\end{equation}
where $\epsilon$ is a small self-loop weight (fixed at zero in this configuration). We then mapped this aggregate to the atom's updated embedding for that layer using a two-layer feed-forward network. We deliberately chose a progressive widening scheme across the four layers---128, 256, 512, and 1,024 dimensions after the first, second, third, and fourth layers, respectively---rather than a constant width, so that later layers could compose increasingly complex chemical environments from the local neighborhoods aggregated by earlier layers. We then pooled the resulting 1,024-dimensional atom embeddings into one vector through 16-head attention using a single learnable query: the query serves solely as the attention's query term, with the embeddings of the atoms actually present in the molecule as keys and values. This pooling step acts as a cross-attention of the query over the atoms. We passed the resulting pooled vector through a four-layer feed-forward network (progressively sized 1,024 $\rightarrow$ 1,024 $\rightarrow$ 1,024 $\rightarrow$ 1,024 $\rightarrow$ 512) and a normalization step to yield the 512-dimensional graph feature.

\paragraph{Fingerprint branch (Extended Data Fig.~\ref{fig:arch-b}).}
We complemented the graph with a 2,048-bit Morgan (circular) fingerprint computed at radius 3, which hashes the substructural environment surrounding each atom, out to three bonds away, into a fixed-length binary vector. This provides a global, order-invariant summary of substructure content that complements the local, connectivity-driven view of the graph branch. Because this fingerprint is already a fixed-length vector, we encoded it directly with a deep feed-forward network rather than any pooling mechanism. We used four linear layers of widths 2,048 $\rightarrow$ 1,024 $\rightarrow$ 1,024 $\rightarrow$ 512 $\rightarrow$ 512, each followed by layer normalization, with the first three also applying a ReLU nonlinearity and dropout for regularization. We deliberately omitted both the nonlinearity and dropout from the last layer, so that the resulting 512-dimensional fingerprint feature is a normalized linear projection of the preceding representation, handed unmodified to the shared projection head.

\paragraph{Merged-spectrum branch (Extended Data Fig.~\ref{fig:arch-c}).}
Building on the 939-token vocabulary and \textit{m/z} positional encoding described above (MS/MS peak vocabulary and tokenization), we prepended a learnable CLS token to the sequence of peak-token embeddings---giving a sequence of length $L+1$---and separately initialized a learnable query vector that is not part of this sequence. We processed the full CLS-plus-peak-token sequence through four stacked Transformer encoder layers (8 attention heads, internal feed-forward dimension 1,024; Extended Data Fig.~\ref{fig:arch-tf}). At each layer, the sequence first passes through a standard self-attention sub-layer followed by its own feed-forward network, updating every position. This includes the CLS token, which thereby accumulates a genuine self-attention-based summary of the whole spectrum by attending to, and being attended by, every peak token. Only once this update is complete does the learnable query read out a complementary summary of the same spectrum: it attends, through a separate cross-attention step, over the just-updated sequence as key and value. We combined the result with the query carried over from the previous layer through a residual connection and layer normalization before the next layer begins. After the fourth layer, we concatenated the CLS token's final self-attention output with the query's final cross-attention output---two 64-dimensional vectors---into a single 128-dimensional summary. We projected this through a three-layer feed-forward network (128 $\rightarrow$ 1,024 $\rightarrow$ 1,024 $\rightarrow$ 512, the first two layers followed by a ReLU nonlinearity and dropout and the third left bare) and a final normalization step to yield the 512-dimensional merged-spectrum feature.

\paragraph{Single-spectrum branch (Extended Data Fig.~\ref{fig:arch-d}).}
We processed its own 780-token vocabulary (MS/MS peak vocabulary and tokenization) through the identical four-layer self-attention/cross-attention Transformer stack (Extended Data Fig.~\ref{fig:arch-tf}) and output projection described for the merged branch above. The only difference lies in what we summed into each peak's token embedding before it enters that stack. In addition to the bin embedding and sinusoidal \textit{m/z} positional encoding, we also summed a peak-type embedding---a two-entry lookup table distinguishing fragment ions from neutral losses---and a projected intensity feature---the normalized peak intensity passed through a linear layer and a $\tanh$ nonlinearity---both introduced above (MS/MS peak vocabulary and tokenization). We prepended the resulting enriched token sequence with its own learnable CLS token and paired it with its own learnable query. We processed this through the same (but with different weights) four self-attention-then-cross-attention layers, and concatenated and projected it exactly as for the merged branch, to yield the 512-dimensional single-spectrum feature.

We projected every branch's 512-dimensional feature into the shared space using its own instance of an identically structured feed-forward head (512 $\rightarrow$ 1,024 $\rightarrow$ 512) before L2 normalization. This yielded the final $e_{\mathrm{graph}}$, $e_{\mathrm{FPS}}$, $e_{\mathrm{merged}}$, and $e_{\mathrm{single}}$ embeddings used for contrastive training and inference-time fusion. Counting all learnable weights at the reported checkpoint, the graph branch is by far the largest (Extended Data Table~\ref{tab:params}), reflecting the added capacity of its four widening GINE layers and 16-head attention pooling relative to the comparatively compact spectral Transformers.

\subsection*{Six-term InfoNCE objective}

We trained \name by extending the standard two-view symmetric InfoNCE objective\cite{oord2018} to all six pairwise combinations of the four branch embeddings, $e_{\mathrm{graph}}$, $e_{\mathrm{FPS}}$, $e_{\mathrm{merged}}$, and $e_{\mathrm{single}}$ (Model architecture). We deliberately chose this all-pairs formulation over anchoring training on a single molecule--spectrum alignment---as in JESTR\cite{kalia2025}, which learns one molecule--spectrum pair---because such an anchor pairing leaves the other two branches under-constrained: the fingerprint and single-spectrum embeddings would then receive a training signal only indirectly, through whatever geometry the anchor pair happens to induce, rather than being pulled into a common space with every other view. Averaging the loss over all six unordered pairs among $\{e_{\mathrm{graph}}, e_{\mathrm{FPS}}, e_{\mathrm{merged}}, e_{\mathrm{single}}\}$---molecule--merged, molecule--FPS, molecule--single, merged--FPS, FPS--single, and merged--single---instead makes every branch mutually contrastive with every other branch, which is also the property that inference-time fusion (Inference-time view fusion) later exploits.

For a batch of $N$ compounds and any one of these six pairs $(a, b)$, we treated compound $i$'s two embeddings, $a_i$ and $b_i$, as a positive pair and every other compound $j \neq i$ in the batch as an in-batch negative, in both retrieval directions simultaneously. Because every branch embedding is already L2-normalized at the output of its projection head (Model architecture), the dot product between any two embeddings is exactly their cosine similarity, so no separate normalization step was needed inside the loss itself. For each pair, we minimized:
\begin{equation}
\mathcal{L}_{a,b} = -\frac{1}{2N}\sum_{i=1}^N \left[
\log\frac{\exp(\mathrm{sim}(a_i,b_i)/\tau)}{\sum_j \exp(\mathrm{sim}(a_i,b_j)/\tau)}
+
\log\frac{\exp(\mathrm{sim}(a_i,b_i)/\tau)}{\sum_j \exp(\mathrm{sim}(b_i,a_j)/\tau)}
\right]
\end{equation}
where $\mathrm{sim}(\cdot,\cdot)$ denotes cosine similarity. The first bracketed term scores $a_i$ against every $b_j$ in the batch (retrieving $b$ from $a$); the second term performs the symmetric comparison in the opposite direction ($a$ from $b$), so that neither branch of the pair is preferentially optimized as query or target. The parameter $\tau$ is a single learnable temperature, shared across all six pairwise terms rather than fit separately per pair, so that all six alignments compete on a common similarity scale during training---an otherwise easy pair could not minimize its own loss simply by inflating its logits independently of the other five. We initialized $\tau$ at 0.07 and clamped it to $[0.01, 1.0]$ after every optimizer step to prevent the logits from collapsing to a degenerate scale.

The total training objective was the unweighted mean of the six pairwise losses,
\begin{equation}
\mathcal{L} = \frac{1}{6} \Big(
\mathcal{L}_{\mathrm{graph,merged}} + \mathcal{L}_{\mathrm{graph,FPS}} + \mathcal{L}_{\mathrm{graph,single}}
+ \mathcal{L}_{\mathrm{merged,FPS}} + \mathcal{L}_{\mathrm{FPS,single}} + \mathcal{L}_{\mathrm{merged,single}}
\Big)
\end{equation}
which we left unweighted rather than up-weighting molecule--spectrum pairs over spectrum--spectrum or molecule--molecule pairs, because no single pair is a priori more diagnostic of correct annotation than the others---formula-constrained retrieval ultimately depends on all four branches remaining mutually aligned (Model architecture; Inference-time view fusion). By construction, negatives are drawn from all cross-compound, cross-view combinations present in a training batch (batch size 128; Training protocol), which sharpens the model's ability to discriminate among formula-matched isomers whose global embeddings would otherwise remain close together in the shared space.

\subsection*{Training protocol}

We optimized the network using AdamW with a learning rate of $5 \times 10^{-5}$ and a weight decay of $10^{-4}$. The learning rate followed a 5-epoch linear warmup before transitioning to a ReduceLROnPlateau scheduler (factor 0.8, patience 5 epochs). We trained with a batch size of 128, applying gradient clipping at a norm of 1.0 and a global dropout rate of 0.1 to regularize the encoders. For inexpensive per-epoch monitoring, we additionally tracked formula-constrained validation Recall@1 (Evaluation protocol) on a fixed 100-molecule subset, smoothed as a trailing 20-epoch average, and checkpointed the model whenever either the validation loss or this smoothed recall improved; training ran for up to 500 epochs, with early stopping configured at a 50-epoch patience on this combined criterion. All results reported here use the checkpoint saved at epoch 150, which sits at the peak of this smoothed trajectory (16.1\% trailing Recall@1, essentially tied with the run-wide maximum of 16.2\% one epoch later) after climbing steadily over the first 150 epochs and before a mild decline over the remainder of training. This small-subset signal is used only to select the checkpoint; the numbers reported in Table~\ref{tab:benchmark} come from a separate, full-split evaluation following the complete protocol below (Evaluation protocol).

To construct training batches, we paired the deterministic graph, fingerprint, and consensus merged spectrum for a given molecule with a single spectrum drawn uniformly at random from that molecule's catalog of experimental replicates every time it was sampled, so a different replicate typically contributes on every epoch. Validation and test batches instead assign each molecule one fixed replicate (the catalog entry with the lowest recorded spectrum identifier), keeping the Fused-1 query embedding (Inference-time view fusion) deterministic across epochs and inference runs.

\subsection*{Inference-time view fusion}

At retrieval time, we combined the four trained branches into unified candidate and query representations before ranking by cosine similarity. We deliberately designed this fusion to be asymmetric, reflecting the distinct roles of the structural and spectral views---and, as we detail below, the two sides also differ in whether the blended embedding is renormalized before scoring.

The candidate structural embedding combines the graph and fingerprint branches:
\begin{equation}
e_{\mathrm{cand}} = \alpha\, e_{\mathrm{graph}} + (1-\alpha)\, e_{\mathrm{FPS}}.
\end{equation}
Because $e_{\mathrm{graph}}$ and $e_{\mathrm{FPS}}$ are already unit-norm (Model architecture) and the ranking score is linear in $e_{\mathrm{cand}}$, we scored each candidate directly as a weighted sum of two genuine cosine similarities,
\begin{equation}
\mathrm{sim}(e_{\mathrm{query}}, e_{\mathrm{cand}}) = \alpha\, \mathrm{sim}(e_{\mathrm{query}}, e_{\mathrm{graph}}) + (1-\alpha)\, \mathrm{sim}(e_{\mathrm{query}}, e_{\mathrm{FPS}})
\end{equation}
rather than renormalizing $e_{\mathrm{cand}}$ to unit norm first. These two formulations are not equivalent: renormalizing $e_{\mathrm{cand}}$ before scoring would rescale each candidate's score by a candidate-specific factor---the norm of $\alpha e_{\mathrm{graph}} + (1-\alpha) e_{\mathrm{FPS}}$, which shrinks when the graph and fingerprint branches disagree about a given molecule---introducing a ranking bias tied to how self-consistent a candidate's own two views are, rather than to its similarity with the query. Leaving $e_{\mathrm{cand}}$ unnormalized avoids this bias.

For the query spectral embedding, by contrast, we did renormalize after blending, because the query enters the similarity computation as a single direction rather than as a per-branch weighted vote. We evaluated two distinct fusion paths:
\begin{enumerate}
\item Fused-1: the query combined the merged consensus spectrum with one fixed catalog single spectrum---the entry with the lowest recorded spectrum identifier for that molecule (Training protocol):
\begin{equation}
e_{\mathrm{query}} = \mathrm{normalize}\big(\beta\, e_{\mathrm{merged}} + (1-\beta)\, e_{\mathrm{single-fixed}}\big).
\end{equation}
\item Fused-16: the query combined the merged consensus spectrum with a mean-pooled embedding averaged over $N$ catalog single spectra, itself renormalized after pooling:
\begin{equation}
\overline{e_{\mathrm{single}}}^{N} = \mathrm{normalize}\left(\frac{1}{N}\sum_{n=1}^{N} e_{\mathrm{single},{n}}\right), \qquad
e_{\mathrm{query}} = \mathrm{normalize}\big(\beta\, e_{\mathrm{merged}} + (1-\beta)\, \overline{e_{\mathrm{single}}}^{N}\big).
\end{equation}
\end{enumerate}

Based on rigorous ablations on the validation split (Fig.~\ref{fig:fusion}), we fixed $N=16$ and $\alpha=0.6$ for both paths, setting $\beta=0.45$ for Fused-1 and $\beta=0.2$ for Fused-16; the sweeps that motivate these values are reported in Results (Fig.~\ref{fig:fusion}a--f), and we restate them here only to define the fusion mechanism precisely for reproducibility. The parameters were tuned in sequence: first $N$, with $\beta = 0$ and $\alpha = 1$ (Fig.~\ref{fig:fusion}a,d); then $\beta$ for each path at $\alpha = 1$ (Fig.~\ref{fig:fusion}b,e); then $\alpha$ at the selected $\beta$ (Fig.~\ref{fig:fusion}c,f). All values were fixed on the validation split before the test split was evaluated.

\subsection*{Evaluation protocol}

We evaluated \name strictly on the MassSpecGym molecular-formula-constrained retrieval task\cite{bushuiev2024msgym}. For each query spectrum, the model ranked the true molecule against a decoy set of up to 256 isomeric candidates sharing the exact same molecular formula. We measured performance using Recall@$K$ (hit rate@$K$), the fraction of queries for which the correct molecule is ranked within the top $K$ candidates by cosine similarity, reporting $K \in \{1, 5, 20\}$ for the main benchmark comparison (Table~\ref{tab:benchmark}) and $K \in \{1, 2, 4, 8, 16\}$ for the pool-size sweep (Fig.~\ref{fig:fusion}a,d). Every number reported in Results and Table~\ref{tab:benchmark} is computed once over the complete validation or test split; the lightweight 100-molecule subset and 20-epoch trailing average used only to monitor training and select the reported checkpoint (Training protocol) play no role in these final figures.

To prevent hyperparameter overfitting on the benchmark, we used the official MassSpecGym validation split for all fusion hyperparameter tuning ($N$, $\alpha$, $\beta$) and reserved the test split exclusively for the final reported evaluation. We sourced all baseline performance metrics directly from the corrected formula-known leaderboard in MassSpecGym in the Wild\cite{liu2026} (Table 3), rather than from the original publications, because that audit found that several methods owed part of their reported performance to a candidate-set artifact rather than genuine spectral reasoning: ground-truth SMILES in the original benchmark retained repository-specific formatting while decoy candidates were canonicalized with RDKit, letting a model recognize the correct answer by its formatting alone rather than by matching spectrum to structure---inflating one spectrum--molecule alignment baseline's Recall@1 from 82.4\% to just 6.7\% once this discrepancy was corrected by uniformly RDKit-canonicalizing every query and candidate SMILES string. We report every baseline in Table~\ref{tab:benchmark} under this corrected candidate canonicalization convention, so that \name is compared only against genuine, non-inflated spectral-reasoning performance.

\subsection*{Data availability}

Evaluation uses the public MassSpecGym validation and test identifiers\cite{bushuiev2024msgym}. The training corpus follows the multi-library collection described in Gin\'e et al.\cite{gine2026}, combining public repositories (GNPS2 and MS-DIAL) with licensed commercial libraries (NIST23 and the reduced Agilent-METLIN library).

\subsection*{Code availability}

The source code for training \name, embedding spectra and molecules, and evaluating formula-constrained retrieval is publicly available at \url{https://github.com/manurubo/QuadCoMS}. Because the training corpus includes licensed commercial libraries (NIST23 and the reduced Agilent-METLIN library), the pretrained epoch-150 model weights (\texttt{quadcoms\_epoch150.pt}) are hosted under restricted access on Zenodo (\url{https://doi.org/10.5281/zenodo.25324511}) and are made available to users holding valid licenses upon request.

\section*{Acknowledgements}

This research was supported by project PID2022-142600NB-I00 (M.SP.\ and R.G.) from MCIN/ AEI/ 10.13039/ 501100011033, by the Government of Catalonia (2021SGR-633) (M.SP.\ and R.G.) and by the EU Next Generation, URV and SEPE (2022PMF-INV-10) (M.RB.). The authors thankfully acknowledge the computer resources at MareNostrum5, and the technical support provided by BSC (RES-IM-2025-1-0021).

\section*{Author contributions}
Manuel Ruiz-Botella, Marta Sales-Pardo and Roger Guimer\`a designed the research. Jordi Capellades, Roger Gin\'e and Oscar Yanes compiled and provided the initial MS/MS spectral dataset and contributed domain expertise in mass spectrometry and metabolomics. Manuel Ruiz-Botella developed the methodology, implemented the code for processing the data, training the models, and evaluating retrieval. Manuel Ruiz-Botella performed the analyses and prepared the figures and tables with input from Marta Sales-Pardo and Roger Guimer\`a. Marta Sales-Pardo and Roger Guimer\`a supervised the research. All authors interpreted the results, contributed to writing and revising the manuscript, and approved the final version.

\section*{Competing interests statement}
The authors declare no competing interests.

\bibliography{references}

\begin{thebibliography}{10}
\urlstyle{rm}
\expandafter\ifx\csname url\endcsname\relax
  \def\url#1{\texttt{#1}}\fi
\expandafter\ifx\csname urlprefix\endcsname\relax\def\urlprefix{URL }\fi
\expandafter\ifx\csname doiprefix\endcsname\relax\def\doiprefix{DOI: }\fi
\providecommand{\bibinfo}[2]{#2}
\providecommand{\eprint}[2][]{\url{#2}}

\bibitem{wang2016}
\bibinfo{author}{Wang, M.} \emph{et~al.}
\newblock \bibinfo{journal}{\bibinfo{title}{Sharing and community curation of
  mass spectrometry data with {GNPS}}}.
\newblock {\emph{\JournalTitle{Nature Biotechnology}}}
  \textbf{\bibinfo{volume}{34}}, \bibinfo{pages}{828--837},
  \url{https://doi.org/10.1038/nbt.3597} (\bibinfo{year}{2016}).

\bibitem{wishart2016}
\bibinfo{author}{Wishart, D.~S.}
\newblock \bibinfo{journal}{\bibinfo{title}{Emerging applications of
  metabolomics in drug discovery and precision medicine}}.
\newblock {\emph{\JournalTitle{Nature Reviews Drug Discovery}}}
  \textbf{\bibinfo{volume}{15}}, \bibinfo{pages}{473--484},
  \url{https://doi.org/10.1038/nrd.2016.32} (\bibinfo{year}{2016}).

\bibitem{kind2018}
\bibinfo{author}{Kind, T.} \emph{et~al.}
\newblock \bibinfo{journal}{\bibinfo{title}{Identification of small molecules
  using accurate mass {MS/MS} search}}.
\newblock {\emph{\JournalTitle{Mass Spectrometry Reviews}}}
  \textbf{\bibinfo{volume}{37}}, \bibinfo{pages}{513--532},
  \url{https://doi.org/10.1002/mas.21535} (\bibinfo{year}{2018}).

\bibitem{duehrkop2019}
\bibinfo{author}{D{\"u}hrkop, K.} \emph{et~al.}
\newblock \bibinfo{journal}{\bibinfo{title}{{SIRIUS} 4: a rapid tool for
  turning tandem mass spectra into metabolite structure information}}.
\newblock {\emph{\JournalTitle{Nature Methods}}} \textbf{\bibinfo{volume}{16}},
  \bibinfo{pages}{299--302}, \url{https://doi.org/10.1038/s41592-019-0344-8}
  (\bibinfo{year}{2019}).

\bibitem{kalia2025}
\bibinfo{author}{Kalia, A.}, \bibinfo{author}{Krishnan, D.} \&
  \bibinfo{author}{Hassoun, S.}
\newblock \bibinfo{journal}{\bibinfo{title}{{JESTR}: joint embedding space
  technique for ranking candidate molecules for the annotation of untargeted
  metabolomics data}}.
\newblock {\emph{\JournalTitle{Bioinformatics}}} \textbf{\bibinfo{volume}{41}},
  \bibinfo{pages}{btaf354},
  \url{https://doi.org/10.1093/bioinformatics/btaf354} (\bibinfo{year}{2025}).

\bibitem{martin2024}
\bibinfo{author}{Martin, M.}, \bibinfo{author}{Bittremieux, W.} \&
  \bibinfo{author}{Hassoun, S.}
\newblock \bibinfo{journal}{\bibinfo{title}{Molecular structure discovery for
  untargeted metabolomics using biotransformation rules and global molecular
  networking}}.
\newblock {\emph{\JournalTitle{bioRxiv}}}
  \url{https://doi.org/10.1101/2024.02.06.579148} (\bibinfo{year}{2024}).

\bibitem{gao2025}
\bibinfo{author}{Gao, Y.} \emph{et~al.}
\newblock \bibinfo{journal}{\bibinfo{title}{Charting unknown metabolic
  reactions by mass spectrometry-resolved stable-isotope tracing
  metabolomics}}.
\newblock {\emph{\JournalTitle{Nature Communications}}}
  \textbf{\bibinfo{volume}{16}}, \bibinfo{pages}{5059},
  \url{https://doi.org/10.1038/s41467-025-60258-7} (\bibinfo{year}{2025}).

\bibitem{kind2009}
\bibinfo{author}{Kind, T.} \emph{et~al.}
\newblock \bibinfo{journal}{\bibinfo{title}{{FiehnLib}: mass spectral and
  retention index libraries for metabolomics based on quadrupole and
  time-of-flight gas chromatography/mass spectrometry}}.
\newblock {\emph{\JournalTitle{Analytical Chemistry}}}
  \textbf{\bibinfo{volume}{81}}, \bibinfo{pages}{10038--10048},
  \url{https://doi.org/10.1021/ac9019522} (\bibinfo{year}{2009}).

\bibitem{huber2021}
\bibinfo{author}{Huber, F.} \emph{et~al.}
\newblock \bibinfo{journal}{\bibinfo{title}{{Spec2Vec}: improved mass spectral
  similarity scoring through learning of structural relationships}}.
\newblock {\emph{\JournalTitle{PLoS Computational Biology}}}
  \textbf{\bibinfo{volume}{17}}, \bibinfo{pages}{e1008724},
  \url{https://doi.org/10.1371/journal.pcbi.1008724} (\bibinfo{year}{2021}).

\bibitem{zhang2024}
\bibinfo{author}{Zhang, H.} \emph{et~al.}
\newblock \bibinfo{journal}{\bibinfo{title}{{MSBERT}: embedding tandem mass
  spectra into chemically rational space by mask learning and contrastive
  learning}}.
\newblock {\emph{\JournalTitle{Analytical Chemistry}}}
  \textbf{\bibinfo{volume}{96}}, \bibinfo{pages}{16599--16608},
  \url{https://doi.org/10.1021/acs.analchem.4c03467} (\bibinfo{year}{2024}).

\bibitem{bushuiev2025dreams}
\bibinfo{author}{Bushuiev, R.} \emph{et~al.}
\newblock \bibinfo{journal}{\bibinfo{title}{Self-supervised learning of
  molecular representations from millions of tandem mass spectra using
  {DreaMS}}}.
\newblock {\emph{\JournalTitle{Nature Biotechnology}}}
  \url{https://doi.org/10.1038/s41587-025-02663-3} (\bibinfo{year}{2025}).

\bibitem{faizankhan2025}
\bibinfo{author}{Faizan-Khan, M.} \emph{et~al.}
\newblock \bibinfo{journal}{\bibinfo{title}{{ChemEmbed}: a deep learning
  framework for metabolite identification using enhanced {MS/MS} data and
  multidimensional molecular embeddings}}.
\newblock {\emph{\JournalTitle{Briefings in Bioinformatics}}}
  \textbf{\bibinfo{volume}{27}}, \bibinfo{pages}{bbag054},
  \url{https://doi.org/10.1093/bib/bbag054} (\bibinfo{year}{2026}).

\bibitem{ruttkies2016}
\bibinfo{author}{Ruttkies, C.}, \bibinfo{author}{Schymanski, E.~L.},
  \bibinfo{author}{Wolf, S.}, \bibinfo{author}{Hollender, J.} \&
  \bibinfo{author}{Neumann, S.}
\newblock \bibinfo{journal}{\bibinfo{title}{{MetFrag} relaunched: incorporating
  strategies beyond in silico fragmentation}}.
\newblock {\emph{\JournalTitle{Journal of Cheminformatics}}}
  \textbf{\bibinfo{volume}{8}}, \bibinfo{pages}{3},
  \url{https://doi.org/10.1186/s13321-016-0115-9} (\bibinfo{year}{2016}).

\bibitem{wang2021}
\bibinfo{author}{Wang, F.} \emph{et~al.}
\newblock \bibinfo{journal}{\bibinfo{title}{{CFM-ID} 4.0: more accurate
  {ESI-MS/MS} spectral prediction and compound identification}}.
\newblock {\emph{\JournalTitle{Analytical Chemistry}}}
  \textbf{\bibinfo{volume}{93}}, \bibinfo{pages}{11692--11700},
  \url{https://doi.org/10.1021/acs.analchem.1c01479} (\bibinfo{year}{2021}).

\bibitem{chen2024esp}
\bibinfo{author}{Chen, Y.~Z.}, \bibinfo{author}{Kalia, A.},
  \bibinfo{author}{Zhu, H.}, \bibinfo{author}{Liu, L.-P.} \&
  \bibinfo{author}{Hassoun, S.}
\newblock \bibinfo{journal}{\bibinfo{title}{An ensemble spectral prediction
  ({ESP}) model for metabolite annotation}}.
\newblock {\emph{\JournalTitle{Bioinformatics}}} \textbf{\bibinfo{volume}{40}},
  \bibinfo{pages}{btae490},
  \url{https://doi.org/10.1093/bioinformatics/btae490} (\bibinfo{year}{2024}).

\bibitem{perezribera2025}
\bibinfo{author}{P{\'e}rez-Ribera, M.} \emph{et~al.}
\newblock \bibinfo{journal}{\bibinfo{title}{{SingleFrag}: a deep learning tool
  for {MS/MS} fragment and spectral prediction and metabolite annotation}}.
\newblock {\emph{\JournalTitle{Briefings in Bioinformatics}}}
  \textbf{\bibinfo{volume}{26}}, \bibinfo{pages}{bbaf333},
  \url{https://doi.org/10.1093/bib/bbaf333} (\bibinfo{year}{2025}).

\bibitem{nowatzky2025}
\bibinfo{author}{Nowatzky, Y.} \emph{et~al.}
\newblock \bibinfo{journal}{\bibinfo{title}{{FIORA}: local neighborhood-based
  prediction of compound mass spectra from single fragmentation events}}.
\newblock {\emph{\JournalTitle{Nature Communications}}}
  \textbf{\bibinfo{volume}{16}}, \bibinfo{pages}{2298},
  \url{https://doi.org/10.1038/s41467-025-57422-4} (\bibinfo{year}{2025}).

\bibitem{wang2026glacier}
\bibinfo{author}{Wang, R.}, \bibinfo{author}{Wang, R.} \&
  \bibinfo{author}{Coley, C.~W.}
\newblock \bibinfo{journal}{\bibinfo{title}{{GLACIER}: rethinking mass spectrum
  prediction as an object detection problem}}.
\newblock {\emph{\JournalTitle{arXiv}}}
  \url{https://doi.org/10.48550/arXiv.2606.29161} (\bibinfo{year}{2026}).

\bibitem{duehrkop2015}
\bibinfo{author}{D{\"u}hrkop, K.}, \bibinfo{author}{Shen, H.},
  \bibinfo{author}{Meusel, M.}, \bibinfo{author}{Rousu, J.} \&
  \bibinfo{author}{B{\"o}cker, S.}
\newblock \bibinfo{journal}{\bibinfo{title}{Searching molecular structure
  databases with tandem mass spectra using {CSI:FingerID}}}.
\newblock {\emph{\JournalTitle{Proceedings of the National Academy of Sciences
  of the USA}}} \textbf{\bibinfo{volume}{112}}, \bibinfo{pages}{12580--12585},
  \url{https://doi.org/10.1073/pnas.1509788112} (\bibinfo{year}{2015}).

\bibitem{goldman2023}
\bibinfo{author}{Goldman, S.} \emph{et~al.}
\newblock \bibinfo{journal}{\bibinfo{title}{Annotating metabolite mass spectra
  with domain-inspired chemical formula transformers}}.
\newblock {\emph{\JournalTitle{Nature Machine Intelligence}}}
  \textbf{\bibinfo{volume}{5}}, \bibinfo{pages}{965--979},
  \url{https://doi.org/10.1038/s42256-023-00708-3} (\bibinfo{year}{2023}).

\bibitem{stravs2022}
\bibinfo{author}{Stravs, M.~A.} \emph{et~al.}
\newblock \bibinfo{journal}{\bibinfo{title}{{MSNovelist}: de novo structure
  generation from mass spectra}}.
\newblock {\emph{\JournalTitle{Nature Methods}}} \textbf{\bibinfo{volume}{19}},
  \bibinfo{pages}{865--870}, \url{https://doi.org/10.1038/s41592-022-01486-3}
  (\bibinfo{year}{2022}).

\bibitem{litsa2023}
\bibinfo{author}{Litsa, E.~E.}, \bibinfo{author}{Chenthamarakshan, V.},
  \bibinfo{author}{Das, P.} \& \bibinfo{author}{Kavraki, L.~E.}
\newblock \bibinfo{journal}{\bibinfo{title}{{Spec2Mol}: an end-to-end deep
  learning framework for translating mass spectra to de-novo molecules}}.
\newblock {\emph{\JournalTitle{IEEE/ACM Transactions on Computational Biology
  and Bioinformatics}}} \textbf{\bibinfo{volume}{20}},
  \bibinfo{pages}{3704--3713}, \url{https://doi.org/10.1109/TCBB.2023.3307656}
  (\bibinfo{year}{2023}).

\bibitem{butler2023}
\bibinfo{author}{Butler, T.} \emph{et~al.}
\newblock \bibinfo{journal}{\bibinfo{title}{{MS2Mol}: a transformer model for
  illuminating dark chemical space from mass spectra}}.
\newblock {\emph{\JournalTitle{ChemRxiv}}}
  \url{https://doi.org/10.26434/chemrxiv-2023-vsmpx} (\bibinfo{year}{2023}).

\bibitem{chen2024cmssp}
\bibinfo{author}{Chen, L.} \emph{et~al.}
\newblock \bibinfo{journal}{\bibinfo{title}{{CMSSP}: a contrastive mass
  spectra-structure pretraining model for metabolite identification}}.
\newblock {\emph{\JournalTitle{Analytical Chemistry}}}
  \textbf{\bibinfo{volume}{96}}, \bibinfo{pages}{16871--16881},
  \url{https://doi.org/10.1021/acs.analchem.4c03359} (\bibinfo{year}{2024}).

\bibitem{zhouchen2026}
\bibinfo{author}{Zhou~Chen, Y.} \& \bibinfo{author}{Hassoun, S.}
\newblock \bibinfo{journal}{\bibinfo{title}{Learning from all views: a
  multiview contrastive framework for metabolite annotation}}.
\newblock {\emph{\JournalTitle{Analytical Chemistry}}}
  \url{https://doi.org/10.1021/acs.analchem.5c05675} (\bibinfo{year}{2026}).

\bibitem{chen2026flare}
\bibinfo{author}{Chen, Y.~Z.}, \bibinfo{author}{Rushing, B.} \&
  \bibinfo{author}{Hassoun, S.}
\newblock \bibinfo{journal}{\bibinfo{title}{{FLARE}: fine-grained learning for
  alignment of spectra-molecule representations enhances metabolite
  annotation}}.
\newblock {\emph{\JournalTitle{bioRxiv}}}
  \url{https://doi.org/10.64898/2026.01.27.702086} (\bibinfo{year}{2026}).

\bibitem{krzakala2026}
\bibinfo{author}{Krzakala, P.} \emph{et~al.}
\newblock \bibinfo{journal}{\bibinfo{title}{{MSAlign}: aligning molecule and
  mass spectra foundation models for metabolite identification}}.
\newblock {\emph{\JournalTitle{arXiv}}}
  \url{https://doi.org/10.48550/arXiv.2605.19752} (\bibinfo{year}{2026}).

\bibitem{bushuiev2024msgym}
\bibinfo{author}{Bushuiev, A.} \emph{et~al.}
\newblock \bibinfo{journal}{\bibinfo{title}{{MassSpecGym}: a benchmark for the
  discovery and identification of molecules}}.
\newblock {\emph{\JournalTitle{Advances in Neural Information Processing
  Systems}}} \textbf{\bibinfo{volume}{37}}, \bibinfo{pages}{43105--43141}
  (\bibinfo{year}{2024}).

\bibitem{liu2026}
\bibinfo{author}{Liu, H.} \emph{et~al.}
\newblock \bibinfo{journal}{\bibinfo{title}{{MassSpecGym} in the wild:
  uncovering and correcting evaluation pitfalls in {AI}-driven molecule
  discovery}}.
\newblock {\emph{\JournalTitle{arXiv}}}
  \url{https://doi.org/10.48550/arXiv.2606.19624} (\bibinfo{year}{2026}).

\bibitem{oord2018}
\bibinfo{author}{van~den Oord, A.}, \bibinfo{author}{Li, Y.} \&
  \bibinfo{author}{Vinyals, O.}
\newblock \bibinfo{journal}{\bibinfo{title}{Representation learning with
  contrastive predictive coding}}.
\newblock {\emph{\JournalTitle{arXiv}}}
  \url{https://doi.org/10.48550/arXiv.1807.03748} (\bibinfo{year}{2018}).

\bibitem{gine2026}
\bibinfo{author}{Gin{\'e}, R.}, \bibinfo{author}{P{\'e}rez-L{\'o}pez, I.},
  \bibinfo{author}{Badia, J.~M.}, \bibinfo{author}{Capellades, J.} \&
  \bibinfo{author}{Yanes, O.}
\newblock \bibinfo{journal}{\bibinfo{title}{Benchmarking {MS/MS} featurization
  strategies for machine learning-driven metabolite structure annotation}}.
\newblock {\emph{\JournalTitle{Journal of the American Society for Mass
  Spectrometry}}} \textbf{\bibinfo{volume}{37}}, \bibinfo{pages}{1550--1561},
  \url{https://doi.org/10.1021/jasms.5c00428} (\bibinfo{year}{2026}).

\bibitem{uritboonthai2026}
\bibinfo{author}{Uritboonthai, W.}, \bibinfo{author}{Hoang, L.~T.} \&
  \bibinfo{author}{Siuzdak, G.}
\newblock \bibinfo{journal}{\bibinfo{title}{Convergent fragmentation: a shared
  ion vocabulary limits structure--spectrum fidelity}}.
\newblock {\emph{\JournalTitle{Analytical Chemistry}}}
  \textbf{\bibinfo{volume}{98}}, \bibinfo{pages}{33903--33919},
  \url{https://doi.org/10.1021/acs.analchem.6c05402} (\bibinfo{year}{2026}).

\bibitem{bohde2025diffms}
\bibinfo{author}{Bohde, M.}, \bibinfo{author}{Manjrekar, M.},
  \bibinfo{author}{Wang, R.}, \bibinfo{author}{Ji, S.} \&
  \bibinfo{author}{Coley, C.~W.}
\newblock \bibinfo{title}{{DiffMS}: diffusion generation of molecules
  conditioned on mass spectra}.
\newblock In \emph{\bibinfo{booktitle}{International Conference on Machine
  Learning (ICML)}}, \bibinfo{pages}{4737--4756} (\bibinfo{year}{2025}).

\bibitem{bohde2026frigid}
\bibinfo{author}{Bohde, M.} \emph{et~al.}
\newblock \bibinfo{journal}{\bibinfo{title}{{FRIGID}: scaling diffusion-based
  molecular generation from mass spectra at training and inference time}}.
\newblock {\emph{\JournalTitle{arXiv}}}
  \url{https://doi.org/10.48550/arXiv.2604.16648} (\bibinfo{year}{2026}).

\bibitem{ramesh2022}
\bibinfo{author}{Ramesh, A.} \emph{et~al.}
\newblock \bibinfo{journal}{\bibinfo{title}{Hierarchical text-conditional image
  generation with {CLIP} latents}}.
\newblock {\emph{\JournalTitle{arXiv}}}
  \url{https://doi.org/10.48550/arXiv.2204.06125} (\bibinfo{year}{2022}).

\bibitem{rombach2022}
\bibinfo{author}{Rombach, R.}, \bibinfo{author}{Blattmann, A.},
  \bibinfo{author}{Lorenz, D.}, \bibinfo{author}{Esser, P.} \&
  \bibinfo{author}{Ommer, B.}
\newblock \bibinfo{title}{High-resolution image synthesis with latent diffusion
  models}.
\newblock In \emph{\bibinfo{booktitle}{Proceedings of the IEEE/CVF Conference
  on Computer Vision and Pattern Recognition (CVPR)}},
  \bibinfo{pages}{10684--10695} (\bibinfo{year}{2022}).

\bibitem{lewis2020}
\bibinfo{author}{Lewis, P.} \emph{et~al.}
\newblock \bibinfo{journal}{\bibinfo{title}{Retrieval-augmented generation for
  knowledge-intensive {NLP} tasks}}.
\newblock {\emph{\JournalTitle{Advances in Neural Information Processing
  Systems}}} \textbf{\bibinfo{volume}{33}}, \bibinfo{pages}{9459--9474}
  (\bibinfo{year}{2020}).

\bibitem{liang2022}
\bibinfo{author}{Liang, W.} \emph{et~al.}
\newblock \bibinfo{journal}{\bibinfo{title}{Mind the gap: understanding the
  modality gap in multi-modal contrastive representation learning}}.
\newblock {\emph{\JournalTitle{Advances in Neural Information Processing
  Systems}}} \textbf{\bibinfo{volume}{35}}, \bibinfo{pages}{17612--17625}
  (\bibinfo{year}{2022}).

\bibitem{ruiz2026cocograph}
\bibinfo{author}{Ruiz-Botella, M.}, \bibinfo{author}{Sales-Pardo, M.} \&
  \bibinfo{author}{Guimer{\`a}, R.}
\newblock \bibinfo{journal}{\bibinfo{title}{A collaborative and constrained
  graph diffusion model for generating chemically valid molecules}}.
\newblock {\emph{\JournalTitle{Nature Machine Intelligence}}}
  \url{https://doi.org/10.1038/s42256-026-01229-5} (\bibinfo{year}{2026}).

\end{thebibliography}

\clearpage

\section*{Extended Data}

\renewcommand{\theHtable}{ED.\arabic{table}}
\renewcommand{\thetable}{\arabic{table}}
\renewcommand{\tablename}{Extended Data Table}
\setcounter{table}{0}
\renewcommand{\theHfigure}{ED.\arabic{figure}}
\renewcommand{\thefigure}{\arabic{figure}}
\renewcommand{\figurename}{Extended Data Figure}
\setcounter{figure}{0}

\captionsetup[table]{labelformat=default}
\captionsetup[figure]{labelformat=default}

\begin{table}[h!]
    \centering
    \begin{adjustbox}{max width=\textwidth}
    \begin{tabular}{llrrr}
    \hline
    \textit{Branch} & \textit{Unit} & \textit{Before} & \textit{After} & \textit{Removed} \\
    \hline
    Merged (consensus) & Molecules (full InChIKey) & 69,686 & 66,918 & 2,768 \\
    Merged (consensus) & 2D-structure molecules (InChIKey-14) & 64,167 & 61,469 & 2,698 \\
    Single-spectrum & Spectra & 1,041,737 & 1,009,967 & 31,770 \\
    Single-spectrum & 2D-structure molecules (InChIKey-14) & 64,167 & 61,469 & 2,698 \\
    \hline
    \end{tabular}
    \end{adjustbox}
    \caption{{\bf Training-set size before and after MCES ($<$10) leakage filtering.} We banned any training molecule whose Maximum Common Edge Subgraph distance to a validation or test molecule fell below 10, following the protocol of MassSpecGym in the Wild. The 2D-structure (InChIKey-14) counts confirm that the merged and single branches share the same banned-molecule set.}
    \label{tab:mces}
\end{table}

\begin{table}[h!]
    \centering
    \begin{adjustbox}{max width=\textwidth}
    \begin{tabular}{lrrr}
    \hline
    \textit{Branch} & \textit{Encoder} & \textit{+ projection head} & \textit{Total} \\
    \hline
    Graph & 11.30\,M & 1.05\,M & 12.35\,M \\
    Fingerprint & 3.94\,M & 1.05\,M & 4.99\,M \\
    Merged spectrum & 2.43\,M & 1.05\,M & 3.48\,M \\
    Single spectrum & 2.42\,M & 1.05\,M & 3.47\,M \\
    \textbf{Total (incl.\ temperature $\tau$)} & & & \textbf{24.29\,M} \\
    \hline
    \end{tabular}
    \end{adjustbox}
    \caption{{\bf Learnable parameter counts by branch (encoder + its projection head).} Counts correspond to the reported epoch-150 checkpoint. The graph branch is the largest, reflecting four widening EnhancedGINE layers and 16-head attention pooling relative to the compact spectral Transformers.}
    \label{tab:params}
\end{table}

\begin{figure}[htbp]
  \centering
  \includegraphics[max width=\textwidth,max height=0.92\textheight,keepaspectratio]{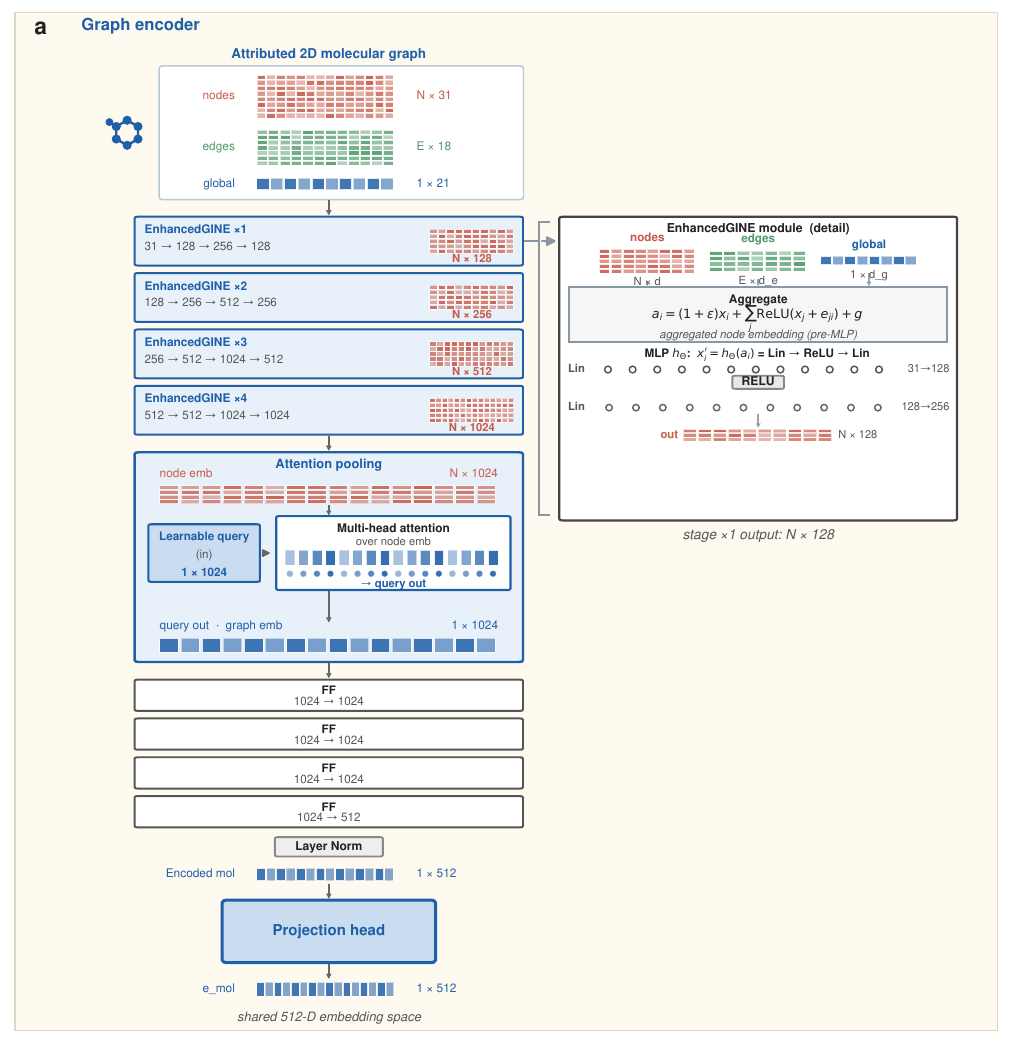}
  \caption{{\bf Graph encoder.} Attributed 2D molecular graphs (31 node, 18 edge, and 21 global features) are processed through four EnhancedGINE layers with progressive widening (31 $\rightarrow$ 128 $\rightarrow$ 256 $\rightarrow$ 512 $\rightarrow$ 1,024), pooled into a single vector via 16-head attention pooling with a learnable query, mapped through a four-layer feed-forward network with LayerNorm to 512 dimensions, and projected (512 $\rightarrow$ 1,024 $\rightarrow$ 512) into the shared space with L2 normalization ($e_{\mathrm{graph}}$).}
  \label{fig:arch-a}
\end{figure}

\begin{figure}[htbp]
  \centering
  \includegraphics[max width=\textwidth,max height=0.92\textheight,keepaspectratio]{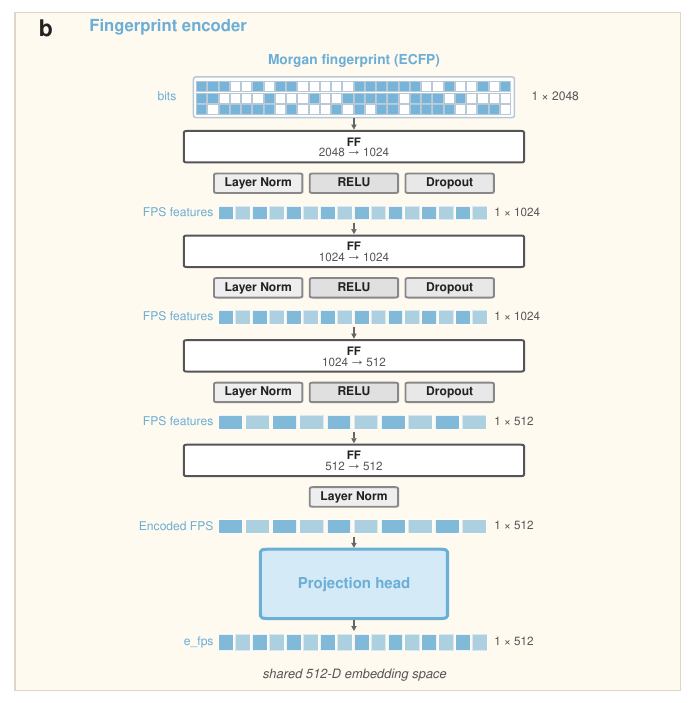}
  \caption{{\bf Fingerprint encoder.} A 2,048-bit Morgan fingerprint is encoded by a deep feed-forward network (2,048 $\rightarrow$ 1,024 $\rightarrow$ 1,024 $\rightarrow$ 512 $\rightarrow$ 512) with LayerNorm, ReLU activations, and dropout, followed by the shared projection head and L2 normalization ($e_{\mathrm{FPS}}$).}
  \label{fig:arch-b}
\end{figure}

\begin{figure}[htbp]
  \centering
  \includegraphics[max width=\textwidth,max height=0.92\textheight,keepaspectratio]{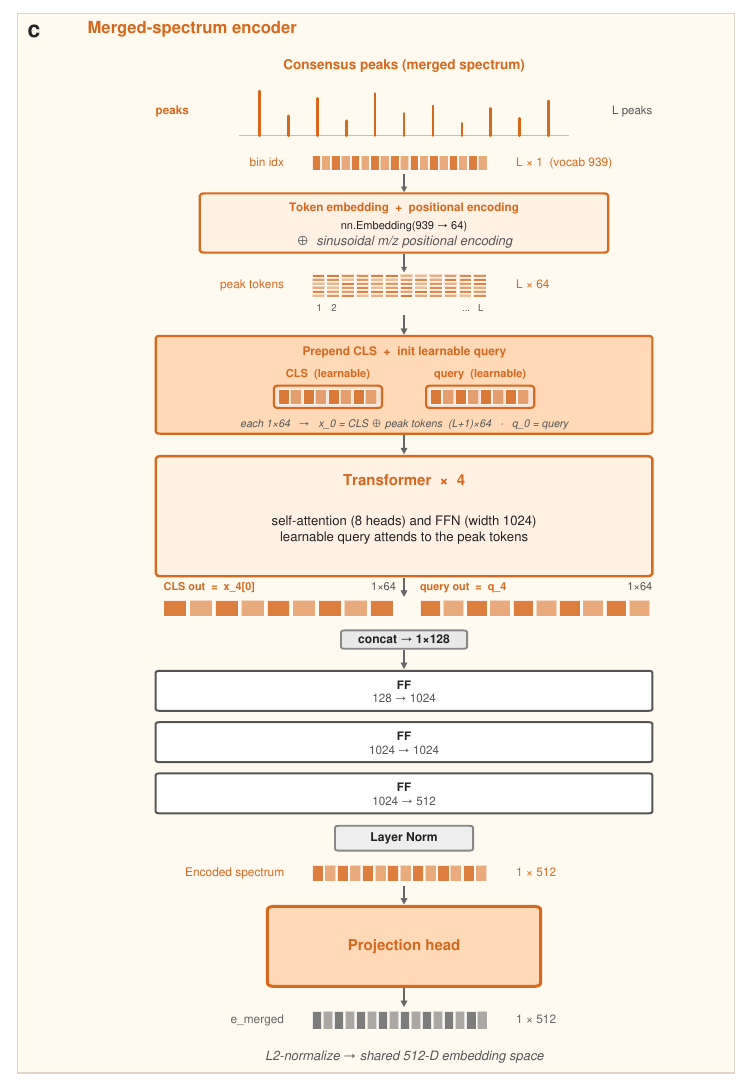}
  \caption{{\bf Merged-spectrum encoder.} Consensus peaks are mapped through a 939-token \textit{m/z} vocabulary, embedded at $d_{\mathrm{model}} = 64$ with sinusoidal \textit{m/z} positional encoding (binary presence only), and prepended with a learnable CLS token and a learnable query. The sequence is then passed through four repeats of the shared Transformer layer (Extended Data Fig.~\ref{fig:arch-tf}). Concatenated CLS and query features are projected to 512 dimensions and mapped through the shared projection head ($e_{\mathrm{merged}}$).}
  \label{fig:arch-c}
\end{figure}

\begin{figure}[htbp]
  \centering
  \includegraphics[max width=\textwidth,max height=0.92\textheight,keepaspectratio]{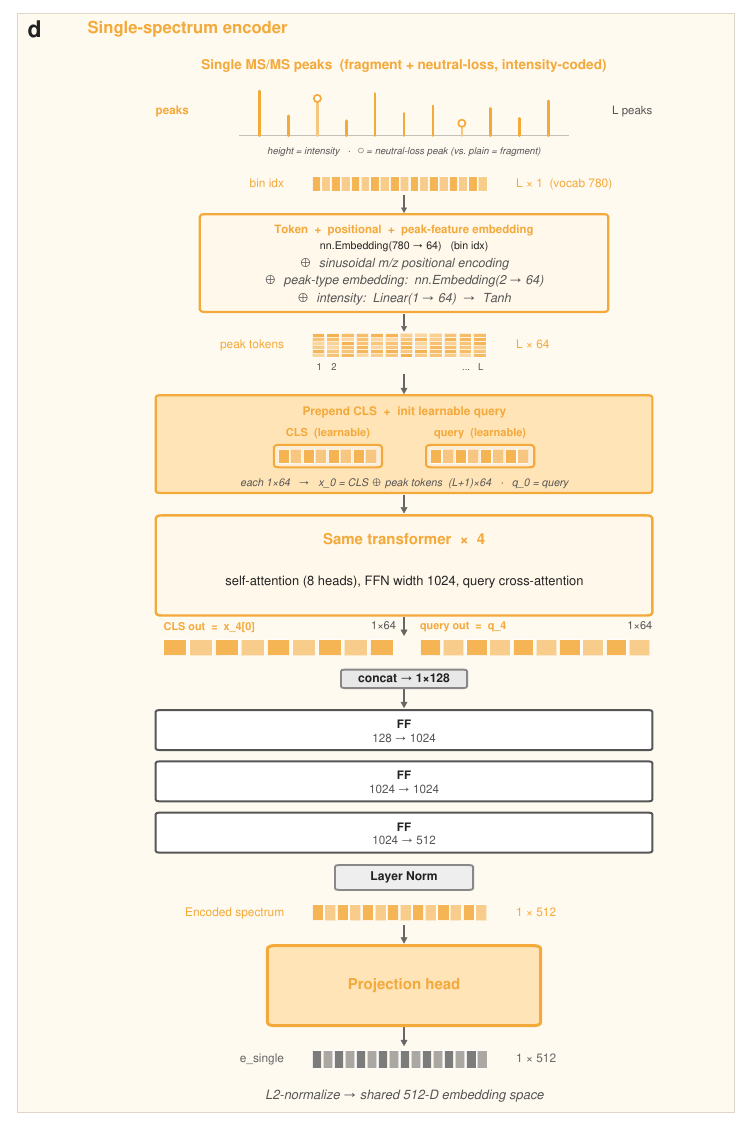}
  \caption{{\bf Single-spectrum encoder.} Same Transformer layer as the merged encoder (Extended Data Fig.~\ref{fig:arch-tf}), with its own weights and a 780-token vocabulary. Each token additionally sums intensity (Linear($1 \rightarrow 64$) $\rightarrow$ Tanh) and peak-type (fragment versus neutral-loss Embedding(2, 64)) features before that layer ($e_{\mathrm{single}}$).}
  \label{fig:arch-d}
\end{figure}

\begin{figure}[htbp]
  \centering
  \includegraphics[max width=\textwidth,max height=0.92\textheight,keepaspectratio]{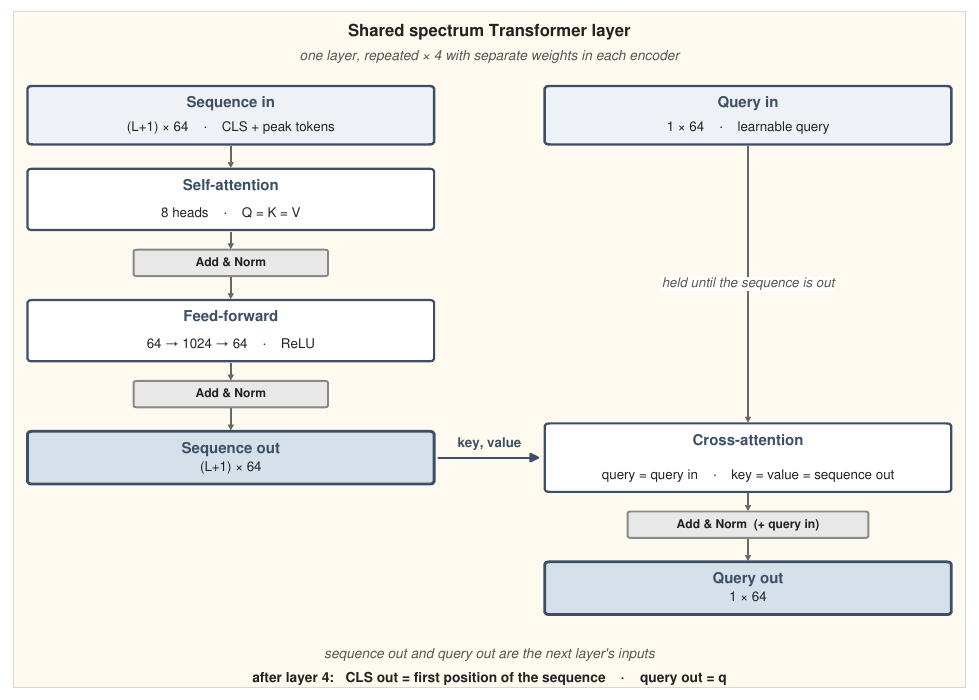}
  \caption{{\bf Shared spectrum Transformer layer.} The merged and single encoders use this same block, repeated four times with separate weights. Each layer first updates the CLS-plus-peak sequence by multi-head self-attention and a feed-forward network (width 1,024), then lets the learnable query read that updated sequence by cross-attention. After the fourth layer, the CLS position and the query are the two 64-dimensional vectors concatenated by both encoders.}
  \label{fig:arch-tf}
\end{figure}

\begin{figure}[htbp]
  \centering
  \includegraphics[max width=\textwidth,max height=0.92\textheight,keepaspectratio]{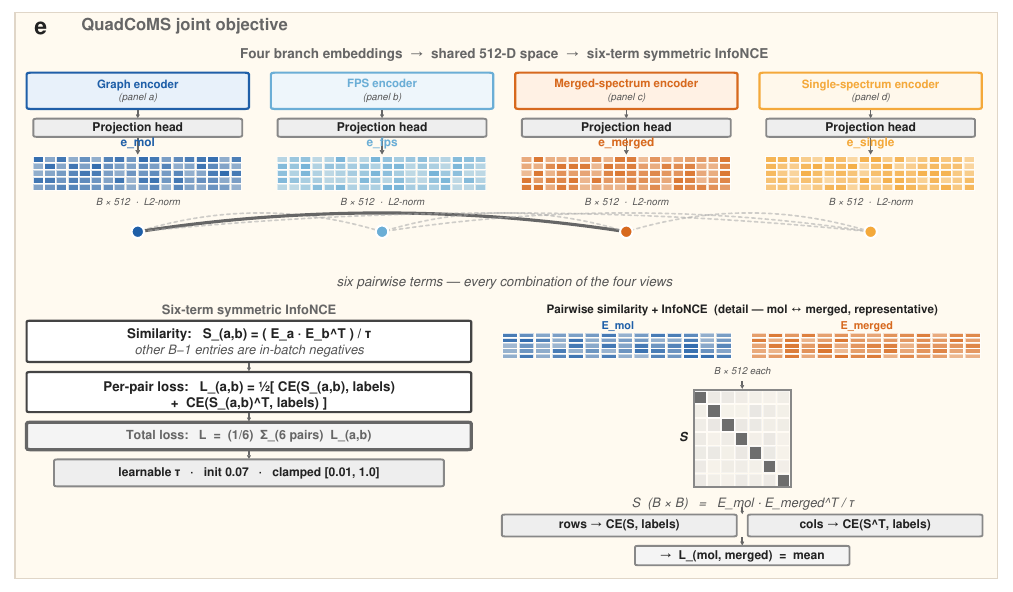}
  \caption{{\bf Shared contrastive head and joint objective.} All four 512-dimensional L2-normalized embeddings are jointly optimized with a six-term symmetric InfoNCE objective across all pairwise view combinations using a learnable temperature $\tau$ (initialized at 0.07).}
  \label{fig:arch-e}
\end{figure}

\clearpage
\section*{Supplementary Information}

\setcounter{section}{0}
\setcounter{table}{0}
\renewcommand{\theHsection}{S.\arabic{section}}
\renewcommand{\thesection}{S\arabic{section}}
\renewcommand{\theHtable}{S.\arabic{table}}
\renewcommand{\thetable}{Supplementary Table \arabic{table}}
\captionsetup[table]{labelformat=extd-only}

\section{Training hyperparameters}

The main text reports the optimizer, learning-rate schedule, batch size, and checkpointing rule used to train \name (Method Details, Training protocol). \ref{tab:hyperparams} collects these settings in one place for reproducibility. All results in the main text use the epoch-150 checkpoint.

\begin{table}[h!]
    \centering
    \begin{adjustbox}{max width=\textwidth}
    \begin{tabular}{ll}
    \hline
    \textit{Setting} & \textit{Value} \\
    \hline
    Optimizer & AdamW \\
    Learning rate & $5 \times 10^{-5}$ \\
    Weight decay & $10^{-4}$ \\
    Warmup & 5-epoch linear warmup \\
    Scheduler & ReduceLROnPlateau (factor 0.8, patience 5) \\
    Batch size & 128 \\
    Gradient clipping & $\ell_2$ norm 1.0 \\
    Dropout & 0.1 \\
    Temperature $\tau$ & learnable; initialized at 0.07; clamped to $[0.01, 1.0]$ \\
    Embedding dimension & 512 \\
    Spectral $d_{\mathrm{model}}$ & 64 \\
    Maximum epochs & 500 \\
    Early stopping patience & 50 epochs \\
    Reported checkpoint & epoch 150 \\
    Fused-1 $\beta$ & 0.45 \\
    Fused-16 $\beta$ & 0.2 \\
    Candidate fusion $\alpha$ & 0.6 \\
    Mean-pool size $N$ & 16 \\
    \hline
    \end{tabular}
    \end{adjustbox}
    \caption{{\bf Training and inference hyperparameters for \name.} Fusion weights $\alpha$, $\beta$, and pool size $N$ were selected on the MassSpecGym validation split and frozen before test-set evaluation.}
    \label{tab:hyperparams}
\end{table}

\section{Vocabulary occupancy statistics}

As described in Method Details, vocabulary bins were retained if their occupancy---the fraction of eligible training spectra (or molecules) carrying a peak at that \textit{m/z}---exceeded a branch-specific threshold. \ref{tab:vocab} summarizes the resulting vocabularies. Occupancy is computed only on the leakage-filtered training corpus.

\begin{table}[h!]
    \centering
    \begin{adjustbox}{max width=\textwidth}
    \begin{tabular}{lrrrrr}
    \hline
    \textit{Branch} & \textit{Threshold} & \textit{Observed bins} & \textit{Retained bins} & \textit{Peak coverage} & Mean selected \textit{m/z} (Da) \\
    \hline
    Merged (consensus) & 2.5\% & 96,925 & 939 & 33.6\% & 217.3 \\
    Single-spectrum & 1.0\% & 99,375 & 780 & 32.2\% & 224.7 \\
    \hline
    \end{tabular}
    \end{adjustbox}
    \caption{{\bf Peak-vocabulary construction on the leakage-filtered training corpus.} Observed bins are distinct 0.01\,Da \textit{m/z} bins with at least one training peak. Peak coverage is the fraction of all training peak occurrences mapped to an in-vocabulary token. Mean selected \textit{m/z} is the mean centre of retained bins on the 0--1000\,Da grid.}
    \label{tab:vocab}
\end{table}

\begingroup
\section{Test-set inference configurations}

Fig.~\ref{fig:fusion}g,h reports Recall@1 for each inference configuration evaluated on the MassSpecGym test split. \ref{tab:testruns} adds Recall@5 and Recall@20 for the same runs. Each row is a separate evaluation of the epoch-150 checkpoint on the 2,785 test queries with 256 formula-matched candidates per query; no parameter was selected on these numbers.

\begin{table}[h!]
    \centering
    
    \begin{adjustbox}{max width=\textwidth}
    \begin{tabular}{lcccrrr}
    \hline
    \textit{Query} & $N$ & $\beta$ & $\alpha$ & \textit{Recall@1} & \textit{Recall@5} & \textit{Recall@20} \\
    \hline
    Merged-only & -- & 1 & 1 & 17.8 & 44.6 & 72.2 \\
    Single & 1 & 0 & 1 & 16.6 & 41.5 & 69.3 \\
    Merged-only & -- & 1 & 0.60 & 21.1 & 47.4 & 73.3 \\
    Single & 1 & 0 & 0.60 & 19.8 & 44.7 & 70.7 \\
    Fused-1 & 1 & 0.45 & 0.60 & 23.6 & 49.8 & 75.6 \\
    \hline
    Single pool & 16 & 0 & 1 & 21.5 & 49.2 & 76.1 \\
    Single pool & 16 & 0 & 0.60 & 25.0 & 53.1 & 77.2 \\
    Fused-16 & 16 & 0.20 & 0.60 & \textbf{25.9} & \textbf{53.8} & \textbf{78.4} \\
    \hline
    \end{tabular}
    \end{adjustbox}
    \caption{{\bf MassSpecGym test-set retrieval for every inference configuration in Fig.~\ref{fig:fusion}g,h.} $\beta$ weights the merged spectrum in the query ($\beta = 1$, merged-only; $\beta = 0$, single-only); $\alpha$ weights the graph embedding in the candidate ($\alpha = 1$, graph-only; $\alpha = 0.60$, graph + fingerprint). $N$ is the number of single spectra mean-pooled into the query. Upper block, one fixed single spectrum per molecule; lower block, $N = 16$ pooled single spectra.}
    \label{tab:testruns}
\end{table}
\endgroup

\end{document}